\pdfoutput=1
\documentclass{article}
\usepackage{microtype}
\usepackage{amsmath,amssymb,mathtools}
\usepackage{array}
\usepackage{tabularx}
\usepackage{booktabs}
\usepackage{graphicx}
\usepackage{subcaption}
\usepackage[table]{xcolor}
\usepackage{arydshln}
\usepackage{multirow}
\usepackage{placeins}
\usepackage{stfloats}
\graphicspath{{fig/}}
\definecolor{adaptblue}{RGB}{232,240,246}
\definecolor{subheadgray}{gray}{0.45}
\definecolor{passgreen}{RGB}{21,128,61}
\definecolor{failred}{RGB}{185,28,28}
\definecolor{optblue}{RGB}{29,78,216}
\newcolumntype{R}[1]{>{\raggedleft\arraybackslash}p{#1}}
\newcommand{\method}{OptLoop}
\newcommand{\onlinegate}{DynamicExit}

\newtheorem{proposition}{Proposition}

\usepackage{hyperref}

\usepackage[preprint]{icml2027}
\usepackage[capitalize,noabbrev]{cleveref}

\icmltitlerunning{OptLoop: Joint Step-and-Loop Allocation for Looped Diffusion Transformers}

\begin{document}

\twocolumn[
  \icmltitle{OptLoop: Joint Step-and-Loop Allocation for Looped Diffusion Transformers}

  \icmlsetsymbol{corr}{*}
  \icmlsetsymbol{leader}{$\dagger$}

  \begin{icmlauthorlist}
    \icmlauthor{Jin Li}{renxing,corr}
    \icmlauthor{Yueye Yang}{hdu}
    \icmlauthor{Tao Chen}{ohfi}
    \icmlauthor{Saikun Sun}{hdu}
    \icmlauthor{Chenhui Wu}{renxing,leader}
  \end{icmlauthorlist}

  \icmlaffiliation{renxing}{Renxing Intelligence}
  \icmlaffiliation{hdu}{Hangzhou Dianzi University}
  \icmlaffiliation{ohfi}{Olympus Hedge Fund Investment Co., Ltd.}

  \icmlcorrespondingauthor{Jin Li}{jinli@hdu.edu.cn}

  \icmlkeywords{Looped Diffusion Transformers, Joint Step-and-Loop Allocation, Markov Dynamic Programming, Inference Acceleration}

  \vskip 0.3in
]

\printAffiliationsAndNotice{\textsuperscript{*}Corresponding author: Jin Li (\texttt{jinli@hdu.edu.cn}).\\ \textsuperscript{$\dagger$}Project leader: Chenhui Wu (\texttt{elbert@renxing.co}).}

\begin{abstract}
Looped diffusion transformers repeat shared blocks at each denoising step, so acceleration can either skip steps via velocity reuse or reduce loop counts. Profiling Looped-DiT shows that fixed overhead outside the loop and straight middle trajectories make skipping incur far less error per millisecond than truncating loops at moderate budgets. Mixed loop counts help when tight budgets leave few active steps. We introduce \method{}, a training-free offline scheduler guided by a discrete ODE error bound. Specifically, it profiles latencies and velocity errors from 12 unlabeled prompts and solves an exact Markov dynamic program over skipping and trained loop counts, producing a static $O(1)$ lookup table without online computation. On Looped-DiT, \method{} matches full depth on GenEval at $4.1\times$ speedup and outperforms uniform, analytic, and caching baselines up to $10\times$. The same schedule transfers zero-shot to DPG-Bench and unseen guidance scales, and \method{} extends to Surjo-Image and SDXSv3.
\end{abstract}

\section{Introduction}
\label{sec:intro}

Looped Transformers increase effective depth without adding parameters by applying a shared group of blocks repeatedly~\cite{dehghani2019universal,giannou2023looped,geiping2025recurrent}. Recent visual generators bring this structure to diffusion backbones, where each denoising step runs fixed blocks before the loop, $k$ passes through the shared core, and decoding blocks afterward~\cite{chng2026looped,goyal2026elt,dooop2026,dylomo2026}. Standard inference runs every step at the full depth $K_{\max}$, which wastes compute whenever the velocity field barely changes across adjacent steps or stabilizes after fewer passes.

Prior diffusion acceleration studies reduce compute along one dimension at a time. Fast ODE solvers and step schedules cut denoising steps~\cite{lu2022dpmsolver,salimans2022progressive,sabour2024ays,esser2024scaling}, while feature caching reuses activations across adjacent steps~\cite{ma2024deepcache,wimbauer2024blockcaching,ma2024learningtocache,chen2024deltadit,liu2025teacache,liu2025taylorseer}. Step-aware schedulers vary network capacity per timestep~\cite{liu2023omsdpm,li2023autodiffusion,yang2024ddsm,pan2024tstitch}, and methods for online early exit halt layers dynamically at runtime~\cite{tang2023deediff,zhang2025adadiff,zhao2025dydit,chng2026looped}. For looped diffusion backbones, a practical tradeoff between steps and loop depth remains open. On Looped-DiT B/16, cutting a step from four loops to one still takes more than half of a full step's runtime because fixed blocks outside the loop dominate, whereas skipping a step avoids running the network at all. Under a fixed latency budget, should inference run fewer loops per step or skip steps via velocity reuse, and when do the two complement each other?

\begin{figure*}[t]
  \centering
  \includegraphics[width=\textwidth]{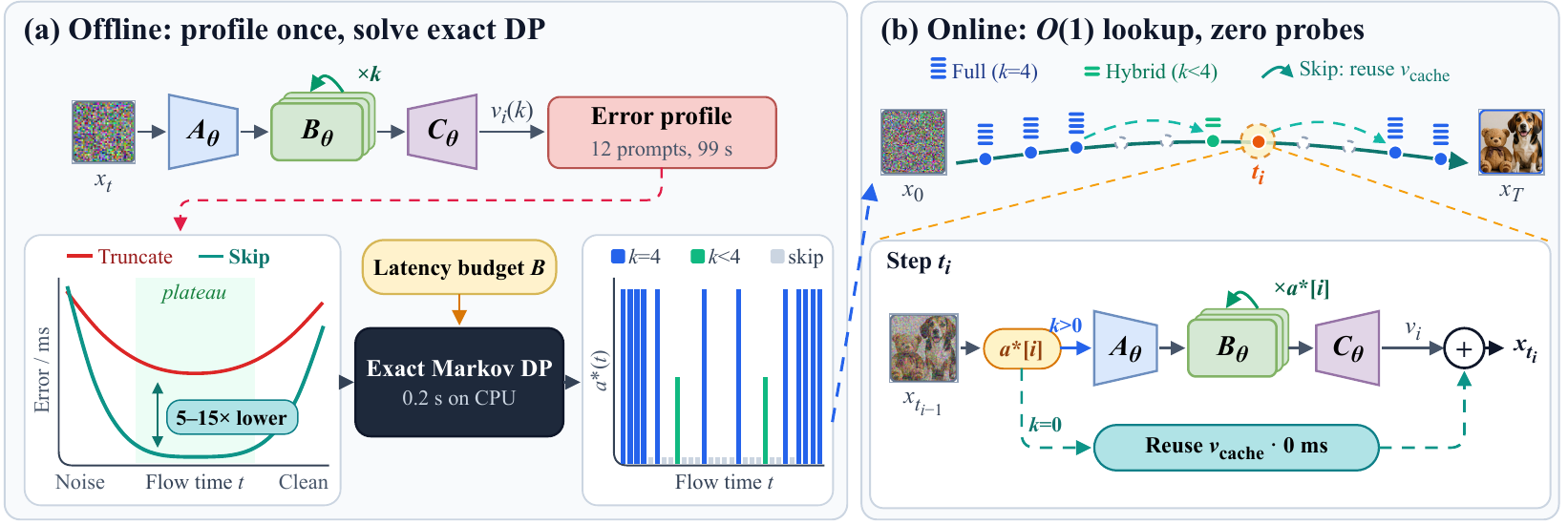}
  \vspace{-8pt}
  \caption{\textbf{From error profiling to static allocation in \method{}.} (a)~Single-pass profiling on 12 prompts (99\,s) measures the fixed latency floor $c_{\mathrm{fix}}{=}0.38$ and both error tables. Since skipping ($k{=}0$) incurs $5\text{--}15\times$ less error per ms across the plateau, exact Markov DP solves a static schedule $a^*[1..T]$ over $T$ steps in 0.2\,s on CPU. (b)~At inference, $O(1)$ lookup runs pre-loop ($A_\theta$), shared ($B_\theta^{a^*[i]}$), and post-loop ($C_\theta$) blocks, or reuses cached velocity $v_{\mathrm{cache}}$ at 0\,ms when $a^*[i]{=}0$.}
  \label{fig:pipeline}
  \vspace{-6pt}
\end{figure*}

As we show in \cref{sec:mechanism}, profiling step latencies alongside velocity errors on Looped-DiT reveals three consistent patterns. First, fixed blocks outside the loop create a substantial latency floor $c_{\mathrm{fix}}$, so truncating loops saves little wall-clock time per step. Second, along the nearly straight middle trajectory, skipping a step ($k=0$) via velocity reuse incurs far less error per millisecond than truncating loops. Third, both loop truncation and velocity reuse exhibit U-shaped errors across flow time, and which step is skipped along with the lag since the last refresh accounts for nearly all variance in reuse error rather than prompt identity. Consequently, uniform step reduction under-samples steep endpoints, loop-only schedules pay fixed overhead across flat middle steps, and online early exit adds per-step runtime overhead, as confirmed in \cref{sec:mechanism,sec:experiments}.

We introduce \method{}, a training-free offline scheduler that unifies step skipping and loop depth inside one Markov dynamic program under a latency budget, shown in \cref{fig:pipeline}. Guided by a discrete ODE error bound covering loop truncation and velocity reuse, \method{} profiles hardware latencies and both error tables from 12 unlabeled prompts in one full-depth pass. For any latency budget, exact Markov dynamic programming over the joint action set $\mathcal{A}=\{0\}\cup\mathcal{K}_{\mathrm{train}}$, where $0$ skips a step and $\mathcal{K}_{\mathrm{train}}$ is the set of trained loop counts, minimizes the calibrated objective on CPU, producing a static $O(1)$ lookup table compatible with batched classifier-free guidance (CFG). Unlike OMS-DPM and AutoDiffusion, which rely on model pools or evolutionary search, \method{} calibrates one frozen checkpoint once without runtime probing, and its action set subsumes loop-only ($0\notin\mathcal{A}$) and step-only ($\mathcal{A}=\{0,K_{\max}\}$) schedules.

Solving this program reveals two operating regimes, analyzed in \cref{sec:phase}. Step skipping outperforms loop truncation at moderate budgets even without fixed overhead, while mixed loop counts become useful at tight budgets or small $c_{\mathrm{fix}}$ once few active steps remain. On GenEval for Looped-DiT B/16, \method{} matches full depth at $4.1\times$ speedup and outperforms uniform reduction, analytic grids, TeaCache, and TaylorSeer up to $10\times$ speedup in accuracy and LPIPS. At tight budgets, mixed depth further improves over step-only schedules. The same Looped-DiT schedule transfers zero-shot to DPG-Bench and unseen CFG scales, while re-profiling extends \method{} to Surjo-Image and SDXSv3.

Our main contributions are as follows.
\begin{itemize}\setlength{\itemsep}{1pt}\setlength{\topsep}{2pt}\setlength{\parsep}{0pt}
\item \textbf{Latency and error analysis.} In \cref{sec:mechanism,sec:phase}, we measure $c_{\mathrm{fix}}$, characterize the U-shaped profiles of truncation and reuse errors, and identify when mixed loop depth becomes beneficial.
\item \textbf{Joint step-and-loop scheduler.} In \cref{sec:method}, we formulate a training-free offline scheduler over $\mathcal{A}=\{0\}\cup\mathcal{K}_{\mathrm{train}}$ guided by a discrete ODE error bound, deployed via $O(1)$ lookup without online computation.
\item \textbf{Empirical validation and generalization.} In \cref{sec:experiments}, we demonstrate consistent accuracy and LPIPS gains across GenEval, DPG-Bench, unseen CFG scales, Surjo-Image, and SDXSv3, while delineating where coupled training limits offline reallocation.
\end{itemize}

\section{Related Work}
\label{sec:related}

\paragraph{Looped Transformers.}
Universal Transformers share weights across recurrent depth~\cite{dehghani2019universal}, linking looped stacks to iterative algorithms~\cite{giannou2023looped} and latent reasoning in language models~\cite{geiping2025recurrent}. Recent visual generators adopt weight-shared looping inside diffusion backbones. Looped-DiT repeats a shared core block group at each denoising step~\cite{chng2026looped}, while ELT and Dooop distill or train elastic loop depth~\cite{goyal2026elt,dooop2026}. DyLoMo-DiT couples loop counts to noise segments via a fixed schedule~\cite{dylomo2026}, and open checkpoints such as Surjo-Image and SDXSv3 expose adjustable loop counts~\cite{surjocard,sdxsv3card}. \method{} operates after training and allocates both step execution and loop depth over each checkpoint's trained support $\mathcal{K}_{\mathrm{train}}$.

\paragraph{Step-aware scheduling and timestep optimization.}
Diffusion and rectified-flow transformers denoise iteratively along ODE trajectories~\cite{sohl2015deep,ho2020ddpm,song2021score,peebles2023dit,chen2024pixart,esser2024scaling}. Beyond fast solvers and distillation~\cite{lu2022dpmsolver,salimans2022progressive}, prior offline schedulers optimize model capacity per step or design non-uniform noise grids. OMS-DPM~\cite{liu2023omsdpm} and DDSM~\cite{yang2024ddsm} assign variable-size networks across steps, AutoDiffusion~\cite{li2023autodiffusion} searches steps and architectures jointly, and T-Stitch~\cite{pan2024tstitch} switches between small and large models along trajectories. Align Your Steps (AYS)~\cite{sabour2024ays} optimizes non-uniform timestep spacing from discretization bounds. \method{} profiles one frozen looped backbone without auxiliary models or evolutionary search, unifying step execution and loop depth inside an exact Markov dynamic program weighted by measured latencies.

\paragraph{Feature caching and adaptive computation.}
Caching methods exploit temporal redundancy across denoising steps, including DeepCache~\cite{ma2024deepcache}, Block Caching~\cite{wimbauer2024blockcaching}, $\Delta$-DiT~\cite{chen2024deltadit}, Learning-to-Cache~\cite{ma2024learningtocache}, TeaCache~\cite{liu2025teacache}, and TaylorSeer~\cite{liu2025taylorseer}. Adaptive computation methods select depth or width dynamically online~\cite{graves2016act,wang2018skipnet,rao2021dynamicvit,elhoushi2024layerskip,raposo2024mod,zhao2025dydit}, including diffusion early exit methods DeeDiff~\cite{tang2023deediff}, AdaDiff~\cite{zhang2025adadiff}, and adaptive looped exits~\cite{chng2026looped,goyal2026elt}. Unlike online early exit, \method{} avoids runtime probing and preserves batched CFG. Unlike cache-only or loop-only methods, it optimizes step execution and loop depth jointly under measured hardware latencies.

\section{Latency and Error Analysis}
\label{sec:mechanism}

Effective compute allocation in looped diffusion transformers requires comparing both ways to reduce inference latency: truncating loop iterations inside a step ($k\in\mathcal{K}_{\mathrm{train}}\setminus\{K_{\max}\}$) and skipping an entire step by reusing a cached velocity ($k=0$). We measure hardware step latencies, active truncation and cache-reuse error profiles, and prompt invariance on Looped-DiT B/16.

\subsection{Architecture and Measured Fixed Overhead}

Let $x_t$ denote the noisy state at flow time $t\in[0,1]$ (pure noise at $t=0$ and clean image at $t=1$) and $c$ denote the text condition. A looped denoiser with parameters $\theta$ has three stages: preamble blocks giving hidden state $h_0=A_\theta(x_t,c)$, a shared core iterated $k$ times via $h_r=B_\theta(h_{r-1})$ for $r=1,\ldots,k$, and decoding blocks giving clean prediction $\hat{x}_k=C_\theta(h_k)$. On Looped-DiT B/16~\cite{chng2026looped} (6 pre-loop, 5 shared core, and 6 post-loop double-stream blocks, with $K_{\max}=4$), the per-branch velocity is $v_k=(\hat{x}_k-x_t)/s_t$ with $s_t=\max(1-t,0.05)$, combined via classifier-free guidance (CFG)~\cite{ho2022cfg}.

Measuring single-image (\texttt{bs=1}) per-step latency $c(k)$ on an A800 GPU yields $c(0)=0.0$\,ms, $c(1)=27.1$\,ms ($54.4\%$), $c(2)=34.8$\,ms ($69.8\%$), $c(3)=42.4$\,ms ($85.1\%$), and $c(4)=49.8$\,ms ($100\%$). Fitting the linear model $c(k)/c(K_{\max})=c_{\mathrm{fix}}+(1-c_{\mathrm{fix}})(k/K_{\max})$ gives an architectural fixed overhead fraction of $c_{\mathrm{fix}}=0.376$ for Looped-DiT B/16. As reported in \cref{sec:transfer}, the same fit gives $c_{\mathrm{fix}}=0.638$ on Surjo-Image and $c_{\mathrm{fix}}=0.175$ on SDXSv3. Each truncated loop saves only $15.2\%$ of a full step's wall-clock latency, whereas skipping a step saves $100\%$.

\subsection{Active Truncation vs.\ Markov Cache Reuse}

\begin{figure*}[t]
  \centering
  \includegraphics[width=0.96\textwidth]{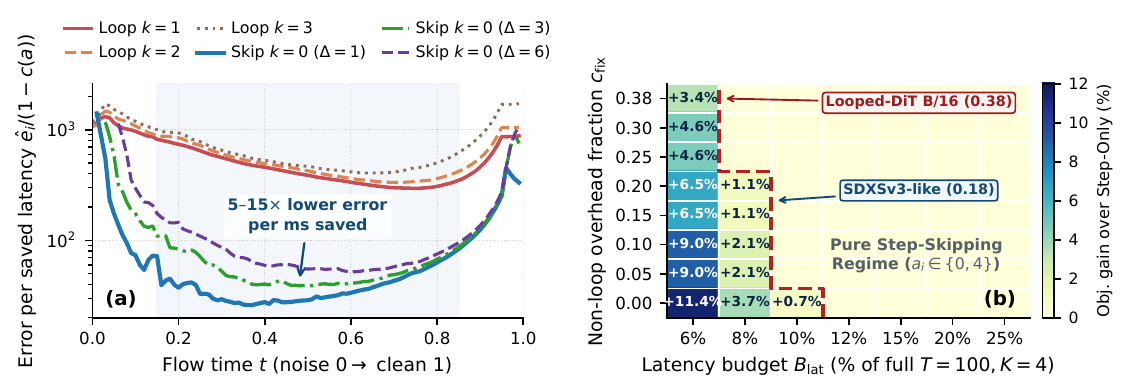}
  \caption{\textbf{Normalized error profiles and regime boundary.} (a) Velocity error $\hat{e}_i$ over saved latency $1-c(a)/c(K_{\max})$ for action $a$ at step $i$ ($T{=}100$, 12 prompts), comparing truncation ($k{\in}\{1,2,3\}$) and skipping ($k{=}0$, lags $\Delta{\in}\{1,3,6\}$). (b) Markov DP gain of joint $\{0..4\}$ over step-only $\{0,4\}$ across fixed overhead $c_{\mathrm{fix}}$ and budget $B_{\mathrm{lat}}$.}
  \label{fig:error_phase}
\end{figure*}

Along 12 full-depth trajectories over $T=100$ steps, let $v_i(k)$ be the CFG velocity at step $i$ with $k$ loops. We measure active truncation error $\hat{e}_i^{\mathrm{act}}(k)=\|v_i(k)-v_i(K_{\max})\|_2$ and Markov cache error $\hat{e}_i^{\mathrm{cache}}(\Delta,k_{\mathrm{last}})=\|v_{i-\Delta}(k_{\mathrm{last}})-v_i(K_{\max})\|_2$ when reusing a velocity from $\Delta$ steps earlier at depth $k_{\mathrm{last}}$. Dividing each error by the saved latency fraction $1-c(a)/c(K_{\max})$ for action $a\in\mathcal{A}$ places both actions on a common hardware cost scale, shown in \cref{fig:error_phase}(a). Three consistent patterns emerge.

\paragraph{U-shaped sensitivity in both error modes.}
Active truncation errors peak near both endpoints ($300\text{--}615$ over $t\in[0,0.25]$ and $220\text{--}520$ over $t\in[0.85,1.0]$, compared with $141\text{--}220$ across $t\in[0.35,0.85]$). The $s_t$-free relative error $\|v_1-v_4\|_2/\|v_4\|_2$ shows an even steeper U-shape, rising by $4.1\times$ early and $7.2\times$ late, as detailed in \cref{sec:appendix-calibration}. Markov cache errors are sharper still at both ends. Specifically, $\hat{e}_i^{\mathrm{cache}}(1,4)$ drops from $882.1$ at $t=0.02$ to $26.3\text{--}37.6$ across $t\in[0.20,0.65]$, then rises to $358.3$ at $t=0.98$. This explains why uniform step reduction degrades sharply at low step counts, because a wide initial Euler stride skips across the curvature spike near $t\approx 0$.

\paragraph{Step skipping outperforms loop truncation in middle steps.}
Across the nearly linear rectified-flow plateau ($t\in[0.15,0.85]$), reusing a cached velocity across 1 to 6 steps incurs $26\text{--}75$ velocity error while saving $100\%$ of step latency. By contrast, active loop truncation ($k\in\{1,2,3\}$) incurs $61\text{--}340$ error while saving only $15\text{--}46\%$ of step latency, yielding $5\text{--}15\times$ higher error per millisecond saved in \cref{fig:error_phase}(a). We also test hidden-space loop-residual reuse $C_\theta(h_k(x_t)+\Delta h_{k\to 4}^{\mathrm{last}})$, where $\Delta h_{k\to 4}^{\mathrm{last}}$ is $h_4-h_k$ cached from an earlier full-depth step; this cuts active error by $2.7\text{--}3.6\times$ but still pays $c_{\mathrm{fix}}=37.6\%$ and stays worse than $k=0$ skipping, as verified in \cref{sec:appendix-calibration}.

\paragraph{Non-convex loop gains.}
At every measured step (100/100), discrete loop gains violate convexity ($\hat{e}_i^{\mathrm{act}}(1)-\hat{e}_i^{\mathrm{act}}(2) < \hat{e}_i^{\mathrm{act}}(2)-\hat{e}_i^{\mathrm{act}}(3)$ or $\hat{e}_i^{\mathrm{act}}(2)-\hat{e}_i^{\mathrm{act}}(3) < \hat{e}_i^{\mathrm{act}}(3)$), so one-loop-at-a-time greedy allocation stalls at suboptimal intermediate depths.

\subsection{Timestep Sufficiency and Online Halting Overhead}

Static scheduling is justified only if timestep and lag structure dominate prompt-specific variation. Running two-way ANOVA across 60 individually profiled prompts shows that timestep and lag structure explains $92.75\%$ of variance in Markov cache error, compared with only $2.57\%$ for prompt identity (and $64.90\%$ vs.\ $17.16\%$ for active truncation).

Online early exit struggles to balance perceptual fidelity and wall-clock speed because runtime probing offsets depth savings. We evaluate \onlinegate{}, our training-free online early exit baseline defined in \cref{sec:appendix-controls}, which probes intermediate loop velocities and halts once velocity and contraction residuals fall below thresholds. Across six settings on 32 held-out prompts (A100, \texttt{bs=1}, full latency $7.29$\,s), aggressive tolerances ($\text{tol}\in\{0.035,0.05,0.10,0.20\}$) lower latency only to $71.7\text{--}92.1\%$ with high drift ($\text{LPIPS}=0.289\text{--}0.315$, $\text{PSNR}=16.2\text{--}16.6$\,dB). Tightening to $\text{tol}=0.02$ improves LPIPS to $0.039\text{--}0.046$, but probe overhead raises latency to $105.4\text{--}106.4\%$, slower than fixed full depth. Matched-budget static controls also match \onlinegate{} on 426 held-out GenEval prompts, passing 368 and 370 compared with 368 in \cref{sec:appendix-controls}. Offline static allocation therefore eliminates probe overhead and preserves batched CFG at matched quality.

Finally, any allocator must stay within a checkpoint's trained depth support $\mathcal{K}_{\mathrm{train}}$ and check for coupling between loop depth and timestep during training, such as the fixed two-level \texttt{PassSchedule} of DyLoMo-DiT-B examined in \cref{sec:transfer}.

\section{\method{}: Joint Step-and-Loop Allocation}
\label{sec:method}

Guided by the analysis in \cref{sec:mechanism}, we formulate a training-free framework that jointly allocates \emph{step execution} ($a_i=0$ for skipping and $a_i>0$ for active steps) and \emph{loop depth} ($a_i\in\mathcal{K}_{\mathrm{train}}$) under measured hardware latencies. \Cref{fig:pipeline} illustrates the full workflow. Let $0=t_0<\cdots<t_T=1$ be a reference sampling grid with $\Delta t_i=t_i-t_{i-1}$, and define the unified action space
\begin{equation}
  \mathcal{A} = \{0\} \cup \mathcal{K}_{\mathrm{train}},
  \label{eq:action_space}
\end{equation}
where $a_i=0$ skips the denoiser at step $i$ and reuses the cached CFG velocity from the most recent active step $i-\Delta_i$ (with depth $k_{\mathrm{last}}=a_{i-\Delta_i}\in\mathcal{K}_{\mathrm{train}}$ and hardware cost $c(0)=0$), while $a_i=k\in\mathcal{K}_{\mathrm{train}}$ runs $k$ shared-block iterations at measured latency cost $c(k)$ and refreshes the velocity cache. Step $i=1$ must be active ($a_1\in\mathcal{K}_{\mathrm{train}}$). In Euler integration, consecutive $a_i=0$ actions are algebraically equivalent to taking larger non-uniform Euler strides while preserving the reference-grid formulation for both caching and mixed depth.

\subsection{Unified Discrete ODE Trajectory Error Bound}

Let $v_\theta(x,t;k)$ be the CFG-guided velocity field with $k$ loops. Active truncation and cached reuse perturb step $i$ relative to the reference velocity $v_i^\star=v_\theta(x_{i-1}^\star,t_{i-1};K_{\max})$ along the full-depth trajectory $\{x_i^\star\}$. Let $\tilde{v}_i(a_i,\Delta_i,k_{\mathrm{last}})$ denote the velocity applied at step $i$ along $x^\star$:
\begin{equation}
  \tilde{v}_i =
  \begin{cases}
    v_\theta(x_{i-1}^\star,t_{i-1};k) & \text{if } a_i=k\in\mathcal{K}_{\mathrm{train}}, \\
    v_\theta(x_{i-1-\Delta_i}^\star,t_{i-1-\Delta_i};k_{\mathrm{last}}) & \text{if } a_i=0.
  \end{cases}
  \label{eq:vel_unified}
\end{equation}

\begin{proposition}[Unified Discrete ODE Error Bound]
\label{prop:ode_bound}
Assume that for every $k\in\mathcal{K}_{\mathrm{train}}$, the CFG-guided velocity field $v_\theta(\cdot,t_{i-1};k)$ is $L_i$-Lipschitz on a region containing both the scheduled trajectory $\{x_i\}$ and the full-depth reference trajectory $\{x_i^\star\}$ from the same initial noise and prompt. Define the expected local velocity error at step $i$ as
\begin{equation}
  e_i(a_i,\Delta_i,k_{\mathrm{last}}) = \mathbb{E}\!\left[\|\tilde{v}_i-v_i^\star\|_2\right],
  \label{eq:unified_err}
\end{equation}
which equals $e_i^{\mathrm{act}}(k)$ when $a_i=k>0$ (with $e_i^{\mathrm{act}}(K_{\max})=0$) and $e_i^{\mathrm{cache}}(\Delta_i,k_{\mathrm{last}})$ when $a_i=0$. Then any static joint schedule $a=(a_1,\ldots,a_T)\in\mathcal{A}^T$ with $a_1>0$ satisfies
\begin{equation}
\begin{aligned}
  \mathbb{E}\!\left[\|x_T-x_T^\star\|_2\right]
  &\le \sum_{i=1}^{T} w_i \Delta t_i \, e_i(a_i,\Delta_i,k_{\mathrm{last}}), \\
  w_i &= \prod_{j=i+1}^{T}\!\left(1+\bar{L}_j \Delta t_j\right),
\end{aligned}
  \label{eq:ode_bound}
\end{equation}
where $\bar{L}_j=L_j$ at active steps ($a_j>0$) and $\bar{L}_j=L_{j-\Delta_j}$ at skipped steps ($a_j=0$, bounding sensitivity through the reused anchor state).
\end{proposition}

\paragraph{Proof sketch.}
At an active step $a_i=k>0$, adding and subtracting $v_\theta(x_{i-1}^\star,t_{i-1};k)$ and applying the triangle inequality gives $\delta_i\le (1+L_i\Delta t_i)\delta_{i-1}+\Delta t_i e_i^{\mathrm{act}}(k)$ for $\delta_i=\mathbb{E}\|x_i-x_i^\star\|_2$. At a skipped step $a_i=0$ reusing the anchor at $j=i-\Delta_i$, adding and subtracting $v_\theta(x_{j-1}^\star,t_{j-1};k_{\mathrm{last}})$ bounds the state discrepancy by $\delta_{i-1}+\Delta t_i L_j\delta_{j-1}+\Delta t_i e_i^{\mathrm{cache}}(\Delta_i,k_{\mathrm{last}})$. Using $\delta_{j-1}\le \max_{m<i}\delta_m$ and unrolling the monotone upper sequence from $i=1$ to $T$ yields \cref{eq:ode_bound}. The complete proof is given in \cref{sec:appendix-theory}.

\paragraph{Empirical surrogate and weighting.}
\Cref{eq:ode_bound} motivates an additive Markov objective $\mathcal{J}(a)=\sum_{i=1}^{T} \alpha_i\,\hat{e}_i(a_i,\Delta_i,k_{\mathrm{last}})$ with step weights $\alpha_i\ge 0$ and empirical mean $\hat{e}_i$ of \cref{eq:unified_err} over $M$ prompts. Because the worst-case Lipschitz factor $w_i$ becomes loose near $t\to 1$ where $s_t=0.05$, our default uses uniform weights $\alpha_i=1$ (equivalent to $\alpha_i=\Delta t_i$ on a uniform grid) so that steep anchors are kept at both trajectory endpoints. As verified in \cref{sec:ablations}, uniform $\alpha_i=1$ outperforms prediction weights $\alpha_i=s_{t_{i-1}}$ in both GenEval accuracy and perceptual fidelity because clean-endpoint steps preserve fine visual detail.

\begin{algorithm}[t]
\caption{\method{}: single-pass profiling and exact Markov DP}
\label{alg:optloop}
\footnotesize
\begin{algorithmic}[1]
\STATE Input frozen denoiser $v_\theta$, grid $\{t_i\}_{i=0}^{T}$, support $\mathcal{K}_{\mathrm{train}}$, prompts $\{c_m\}_{m=1}^{M}$, quantized costs $c(k)$, budget $B_{\mathrm{lat}}$, max skip run $R_{\max}$, weights $\alpha_i$.
\STATE Initialize $\hat{e}^{\mathrm{act}}\leftarrow 0$, $\hat{e}^{\mathrm{cache}}\leftarrow 0$.
\FOR{$m=1$ to $M$}
  \STATE Sample $x_0^\star$, initialize velocity history ring buffer $\mathcal{H}\leftarrow []$.
  \FOR{$i=1$ to $T$}
    \STATE Run $K_{\max}$ loops at $(x_{i-1}^\star,t_{i-1},c_m)$ and decode guided $v_i(k)$ for all $k\in\mathcal{K}_{\mathrm{train}}$.
    \STATE $\hat{e}_i^{\mathrm{act}}(k)\leftarrow \hat{e}_i^{\mathrm{act}}(k)+\|v_i(k)-v_i(K_{\max})\|_2$.
    \FOR{$\Delta=1$ to $\min(i-1, R_{\max})$ and $k_l\in\mathcal{K}_{\mathrm{train}}$}
      \STATE $\hat{e}_i^{\mathrm{cache}}(\Delta,k_l)\leftarrow \hat{e}_i^{\mathrm{cache}}(\Delta,k_l)+\|\mathcal{H}[-\Delta][k_l]-v_i(K_{\max})\|_2$.
    \ENDFOR
    \STATE Push $\{v_i(k)\}$ onto $\mathcal{H}$ (keep last $R_{\max}$); advance $x_i^\star\leftarrow x_{i-1}^\star+\Delta t_i v_i(K_{\max})$.
  \ENDFOR
\ENDFOR
\STATE Divide $\hat{e}^{\mathrm{act}}$ and $\hat{e}^{\mathrm{cache}}$ by $M$.
\STATE Initialize $\mathrm{DP}[0,\cdot,\cdot,\cdot]\leftarrow +\infty$; set $\mathrm{DP}[1,c(k),0,k]\leftarrow \alpha_1\hat{e}_1^{\mathrm{act}}(k)$ for $k\in\mathcal{K}_{\mathrm{train}}$.
\FOR{$i=2$ to $T$}
  \STATE Update $\mathrm{DP}[i,b,0,k]$ via \cref{eq:dp_active} and $\mathrm{DP}[i,b,r,k_l]$ via \cref{eq:dp_skip}; store backpointers.
\ENDFOR
\STATE Backtrack from $\arg\min_{b\le B_{\mathrm{lat}},\,r,\,k_l}\mathrm{DP}[T,b,r,k_l]$ and return $a^*[1..T]$.
\end{algorithmic}
\end{algorithm}

\subsection{Single-Pass Calibration and Exact Markov DP}

\paragraph{Single-pass calibration.}
As summarized in \cref{alg:optloop}, profiling both $\hat{e}_i^{\mathrm{act}}(k)$ and $\hat{e}_i^{\mathrm{cache}}(\Delta,k_l)$ requires \emph{no extra denoiser forward passes} beyond a single full-depth rollout on $M=12$ unlabeled prompts. Maintaining a ring buffer of decoded velocities over the last $R_{\max}$ steps (max skip run) accumulates all Markov cache errors in $99$\,s on one A800 GPU. Quantizing measured step latencies so that $c(K_{\max})=100$ (1\% step-latency resolution, with $c(0)=0$) maps any target latency fraction $\rho\in(0,1]$ to integer budget $B_{\mathrm{lat}}=\lfloor 100\,\rho\,T\rfloor$.

\paragraph{Exact Markov DP recurrence.}
Because skipping step $i$ depends on the lag $r=\Delta_i$ and depth $k_{\mathrm{last}}$ of the previous active anchor, independent per-step knapsack DP cannot model velocity caching. We define $\mathrm{DP}[i,b,r,k_l]$ as the minimum weighted cumulative error over steps $1..i$ using quantized latency $b\le B_{\mathrm{lat}}$, ending with skip run-length $r\in\{0,\ldots,R_{\max}\}$ ($r=0$ means step $i$ is active with depth $k_l$) and last active depth $k_l\equiv k_{\mathrm{last}}\in\mathcal{K}_{\mathrm{train}}$. Transitions are exact:
\begin{align}
  \mathrm{DP}[i,b,0,k] &= \min_{r',k'_l}\mathrm{DP}[i{-}1,b{-}c(k),r',k'_l] \nonumber\\
  &\qquad + \alpha_i\hat{e}_i^{\mathrm{act}}(k), \label{eq:dp_active}\\
  \mathrm{DP}[i,b,r,k_l] &= \mathrm{DP}[i{-}1,b,r{-}1,k_l] + \alpha_i\hat{e}_i^{\mathrm{cache}}(r,k_l) \label{eq:dp_skip}
\end{align}
where $r\ge 1$. Backtracking from the minimum over $b\le B_{\mathrm{lat}}$, $r$, and $k_l$ in $\mathrm{DP}[T,b,r,k_l]$ recovers the globally optimal static schedule $a^*[1..T]$ for the calibrated Markov surrogate.

\paragraph{Complexity and special cases.}
Vectorizing over budget $b$ executes \cref{eq:dp_active,eq:dp_skip} in $O(T B_{\mathrm{lat}} R_{\max} |\mathcal{K}_{\mathrm{train}}|^2)$ time, taking $0.09\text{--}0.25$\,s on CPU for $T=100, R_{\max}=35, |\mathcal{K}_{\mathrm{train}}|=4$, and reusing the same 99\,s profile across all budgets. At inference, each step performs an $O(1)$ lookup in $a^*[1..T]$ with no online probes and uniform batched CFG execution. Two natural special cases follow directly from $\mathcal{A}$. Removing $0$ ($\mathcal{A}=\mathcal{K}_{\mathrm{train}}$) recovers fixed-grid \emph{loop-only} multiple-choice knapsack DP (MCKP-DP), while setting $\mathcal{A}=\{0,K_{\max}\}$ recovers pure \emph{step-skipping} (non-uniform Euler) DP.

\subsection{Operating Regimes: Steps vs.\ Loops}
\label{sec:phase}

Solving the unified Markov DP across synthetic non-loop overhead fractions $c_{\mathrm{fix}}\in[0,0.38]$ and latency budgets $B_{\mathrm{lat}}\in[6\%,50\%]$ on Looped-DiT B/16's measured error tables produces the regime diagram in \cref{fig:error_phase}(b), revealing two operating regimes. Across moderate budgets ($B_{\mathrm{lat}}\ge 12\%$), pure step skipping ($\{0,4\}$) outperforms loop truncation even at $c_{\mathrm{fix}}=0.00$, a theoretical pure-loop transformer with zero fixed overhead, because straight trajectories in the middle steps outweigh depth reduction.

Once temporal redundancy saturates at tight budgets or small $c_{\mathrm{fix}}$, \method{} automatically activates mixed depths ($k\in\{1,2,3\}$) at steep steps to buy extra anchor timesteps, cutting objective error by $+3.4\%$ at $(c_{\mathrm{fix}}=0.38, B_{\mathrm{lat}}=6\%)$ and up to $+11.4\%$ at $c_{\mathrm{fix}}=0.00$. Real backbones mirror this boundary, with mixed depths activating at $B_{\mathrm{lat}}=6\%$ on Looped-DiT B/16 ($c_{\mathrm{fix}}=0.376, T=100$), $25\%$ on Surjo-Image ($c_{\mathrm{fix}}=0.638, T=50$), and $35\%$ on SDXSv3 ($c_{\mathrm{fix}}=0.175, T=28$).

\section{Experiments}
\label{sec:experiments}

\subsection{Datasets and Experimental Setup}
\label{sec:setup}

Our primary testbed is frozen Looped-DiT B/16 (260M, $512^2$, $T=100$ Euler steps, CFG 6.0, $\mathcal{K}_{\mathrm{train}}=\{1,2,3,4\}$, $c_{\mathrm{fix}}=0.376$)~\cite{chng2026looped}. We compare \method{} against five baseline families: uniform step reduction ($T\in\{10,15,25,50,100\}$ at fixed loop depth $N=4$), uniform depth reduction ($N\in\{1,2\}$ at $T=100$), and tuned analytic grids of $M$ steps (\texttt{SD3-Shift}~\cite{esser2024scaling} with shift $s$, \texttt{U-Cosine}, and \texttt{U-Power}). We also include caching baselines, namely TeaCache~\cite{liu2025teacache} (\texttt{blk0} probe on 12 prompts, threshold $\text{th}$) and TaylorSeer~\cite{liu2025taylorseer} (order $O$, warmup $\text{fe}$, refresh interval $N$), plus loop-only and online controls (Loop-Only MCKP-DP with average depth $\bar{K}$, \texttt{Reverse}, \texttt{NA-Convex}, and \onlinegate{}). Cross-backbone evaluation covers Surjo-Image~\cite{surjocard} ($T=50, c_{\mathrm{fix}}=0.638$), SDXSv3~\cite{sdxsv3card} ($T=28, c_{\mathrm{fix}}=0.175$), and DyLoMo-DiT-B~\cite{dylomo2026}.

Calibration uses 12 unlabeled GenEval prompts (\texttt{idx 0..11}, $99.1$\,s once on one A800 GPU, without evaluator access). Main GenEval~\cite{ghosh2023geneval} experiments follow the standard 4 images/prompt protocol ($553\times 4=2,212$ images per method) with paired random seeds across all 23 methods. To keep calibration and evaluation strictly separate, we report the held-out 541 prompts (\texttt{GE-541}, $2,164$ images, mean$\pm$std over 4 seeds) alongside full 553-prompt scores (\texttt{GE-553}). Perceptual fidelity against \texttt{Fixed T=100, N=4} is measured on the saved PNG images using LPIPS-Alex~\cite{zhang2018lpips}, PSNR, SSIM, CLIP-I, CLIP-T, and 768-D CLIP-FID. All latencies are timed in a single exclusive-A800 session at \texttt{bs=1}, and batched \texttt{bs=8} throughput preserves relative speedups within $1\%$, as detailed in \cref{sec:appendix-implementation}. Zero-shot transfer evaluates full DPG-Bench~\cite{hu2024ella} ($1,065\times 4$) with identical seeds across methods, guidance scales $\mathrm{CFG}\in\{4,8\}$, and four additional benchmarks in \cref{sec:appendix-qualitative}.

\begin{table*}[t]
  \centering
  \caption{\textbf{Main quality and latency results on Looped-DiT B/16} (standard 4 images/prompt GenEval, 2,212 images per method; held-out 541 prompts as mean$\pm$std across 4 paired seeds; unified single-image \texttt{bs=1} latency on an exclusive A800 40\,GB GPU; best per tier in \textbf{bold}).}
  \label{tab:optloop-frontier}
  \scriptsize
  \renewcommand{\arraystretch}{0.80}
  \setlength{\tabcolsep}{4.5pt}
  \begin{tabular}{@{}lrrrrrrrr@{}}
    \toprule
    Method / Schedule & Time (s) $\downarrow$ & Speedup & GE-541 (\%) $\uparrow$ & GE-553 (\%) $\uparrow$ & LPIPS $\downarrow$ & PSNR $\uparrow$ & SSIM $\uparrow$ & CLIP-T $\uparrow$ \\
    \midrule
    Fixed $T{=}100, N{=}4$ (Full Ref.)~\cite{chng2026looped} & 4.96 & 1.00$\times$ & 86.89$\pm$0.42 & 86.89 & 0.0000 & $\infty$ & 1.0000 & 30.97 \\
    \midrule
    \multicolumn{9}{@{}l}{\textcolor{subheadgray}{\textit{Moderate Budget (49--75\% latency; 1.3--2.0$\times$ speedup)}}} \\
    Fixed $T{=}100, N{=}2$ & 3.35 & 1.48$\times$ & \textbf{87.40}$\pm$0.40 & \textbf{87.42} & 0.2910 & 16.63 & 0.7354 & \textbf{31.02} \\
    Fixed $T{=}100, N{=}1$ & 2.63 & 1.89$\times$ & 86.80$\pm$0.87 & 86.81 & 0.4109 & 14.15 & 0.6544 & \textbf{31.02} \\
    Loop-Only \method{} ($T{=}100, \bar{K}{=}2.50$) & 3.70 & 1.34$\times$ & 87.21$\pm$0.64 & 87.21 & 0.1038 & 27.45 & 0.9136 & \textbf{31.02} \\
    Fixed $T{=}50, N{=}4$ (Uniform) & 2.48 & 2.00$\times$ & 86.95$\pm$1.14 & 86.96 & 0.2142 & 18.62 & 0.7966 & 30.82 \\
    TeaCache ($\text{th}{=}0.06$, 49.8 steps)~\cite{liu2025teacache} & 2.81 & 1.76$\times$ & 86.85$\pm$0.96 & 86.86 & 0.0260 & 35.77 & 0.9712 & 30.80 \\
    TaylorSeer ($O{=}1, \text{fe}{=}3, N{=}2$)~\cite{liu2025taylorseer} & 2.51 & 1.97$\times$ & 86.93$\pm$0.64 & 86.93 & 0.1126 & 22.96 & 0.8807 & 30.93 \\
    \rowcolor{adaptblue}
    \method{} (Joint, 50\%) & \textbf{2.43} & \textbf{2.04$\times$} & 87.03$\pm$0.63 & 87.04 & \textbf{0.0089} & \textbf{40.50} & \textbf{0.9899} & 30.99 \\
    \midrule
    \multicolumn{9}{@{}l}{\textcolor{subheadgray}{\textit{High Speedup (20--29\% latency; 3.5--5.1$\times$ speedup)}}} \\
    Fixed $T{=}25, N{=}4$ (Uniform) & 1.24 & 4.00$\times$ & 81.98$\pm$1.14 & 82.05 & 0.4429 & 13.77 & 0.5961 & 29.88 \\
    \texttt{U-Cosine} ($M{=}25$) & 1.24 & 4.00$\times$ & 86.12$\pm$0.54 & 86.14 & 0.1543 & 20.98 & 0.8466 & 30.89 \\
    TeaCache ($\text{th}{=}0.16$, 24.5 steps)~\cite{liu2025teacache} & 1.42 & 3.49$\times$ & 86.37$\pm$0.90 & 86.38 & 0.0755 & 27.22 & 0.9169 & 30.69 \\
    TaylorSeer ($O{=}1, \text{fe}{=}8, N{=}5$)~\cite{liu2025taylorseer} & 1.29 & 3.85$\times$ & 85.83$\pm$1.21 & 85.84 & 0.0739 & 27.07 & 0.9168 & 30.76 \\
    \rowcolor{adaptblue}
    \method{} (Joint, 25\%) & \textbf{1.21} & \textbf{4.08$\times$} & \textbf{87.16}$\pm$0.73 & \textbf{87.17} & \textbf{0.0428} & \textbf{30.90} & \textbf{0.9558} & \textbf{30.97} \\
    \midrule
    \multicolumn{9}{@{}l}{\textcolor{subheadgray}{\textit{Aggressive Speedup (10--17\% latency; 6.0--10.1$\times$ speedup)}}} \\
    Fixed $T{=}15, N{=}4$ (Uniform) & 0.75 & 6.63$\times$ & 66.83$\pm$1.19 & 67.13 & 0.6001 & 12.01 & 0.4182 & 28.70 \\
    \texttt{SD3-Shift} ($s{=}8, M{=}15$)~\cite{esser2024scaling} & 0.74 & 6.70$\times$ & 85.57$\pm$0.90 & 85.58 & 0.1670 & 25.18 & 0.7377 & \textbf{30.95} \\
    TeaCache ($\text{th}{=}0.45$, 12.0 steps)~\cite{liu2025teacache} & 0.83 & 5.99$\times$ & 85.39$\pm$1.53 & 85.41 & 0.2072 & 19.88 & 0.7899 & 30.38 \\
    TaylorSeer ($O{=}1, \text{fe}{=}7, N{=}11$)~\cite{liu2025taylorseer} & 0.74 & 6.68$\times$ & 76.43$\pm$1.11 & 76.45 & 0.4075 & 14.97 & 0.5214 & 29.34 \\
    \method{} (Pred-weighted, 15\%) & \textbf{0.73} & \textbf{6.80$\times$} & 85.92$\pm$1.22 & 85.95 & 0.1453 & \textbf{27.21} & 0.7615 & \textbf{30.95} \\
    \rowcolor{adaptblue}
    \method{} (Joint, 15\%) & 0.74 & 6.67$\times$ & \textbf{86.59}$\pm$0.69 & \textbf{86.60} & \textbf{0.0885} & 25.66 & \textbf{0.9063} & 30.85 \\
    Fixed $T{=}10, N{=}4$ (Uniform) & 0.50 & 9.98$\times$ & 51.37$\pm$1.14 & 51.61 & 0.6600 & 11.57 & 0.3776 & 26.90 \\
    \texttt{SD3-Shift} ($s{=}8, M{=}10$)~\cite{esser2024scaling} & \textbf{0.49} & \textbf{10.06$\times$} & 84.27$\pm$0.84 & 84.30 & 0.2382 & 20.69 & 0.6631 & \textbf{31.03} \\
    TeaCache ($\text{th}{=}0.90$, 7.7 steps)~\cite{liu2025teacache} & 0.58 & 8.58$\times$ & 78.16$\pm$1.08 & 78.15 & 0.4244 & 14.79 & 0.6303 & 29.56 \\
    TaylorSeer ($O{=}1, \text{fe}{=}5, N{=}18$)~\cite{liu2025taylorseer} & 0.50 & 10.01$\times$ & 32.18$\pm$0.39 & 32.38 & 0.7285 & 8.20 & 0.2430 & 24.06 \\
    \rowcolor{adaptblue}
    \method{} (Joint, 10\%) & 0.50 & 9.93$\times$ & \textbf{86.31}$\pm$0.72 & \textbf{86.33} & \textbf{0.1512} & \textbf{22.61} & \textbf{0.8433} & 30.65 \\
    \midrule
    \multicolumn{9}{@{}l}{\textcolor{subheadgray}{\textit{Ultra-Low Budget / Mixed-Depth Activation Regime (5.9\% latency; 16.9$\times$ speedup)}}} \\
    Step-Only DP ($\{0,4\}$, 6\%) & 0.30 & 16.78$\times$ & 76.90$\pm$0.84 & 76.98 & 0.5186 & 12.56 & 0.5678 & 29.62 \\
    \rowcolor{adaptblue}
    \method{} (Joint $\{0,1,2,4\}$, 6\%) & \textbf{0.29} & \textbf{16.91$\times$} & \textbf{80.00}$\pm$0.69 & \textbf{80.02} & \textbf{0.4481} & \textbf{13.73} & \textbf{0.6164} & \textbf{30.16} \\
    \bottomrule
  \end{tabular}
\end{table*}

\subsection{Main Results on Looped-DiT B/16}
\label{sec:quantitative}

\begin{figure*}[t]
  \centering
  \includegraphics[width=0.82\textwidth]{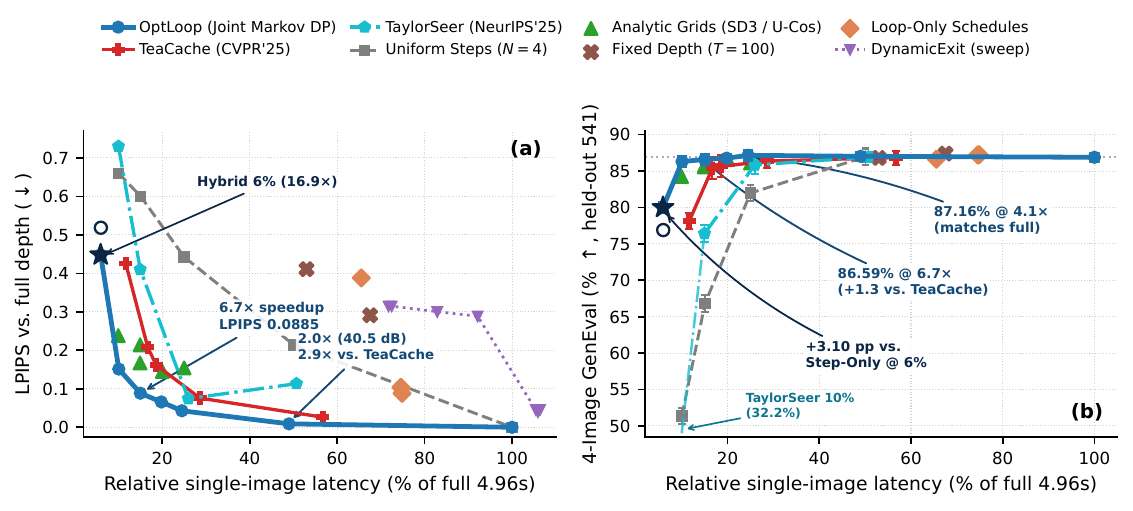}
  \vspace{-6pt}
  \caption{\textbf{Quality and latency frontier on Looped-DiT B/16.} (a) Perceptual distance (LPIPS $\downarrow$) and (b) standard 4-image GenEval accuracy (\%, mean$\pm$std across 4 paired seeds on 541 held-out prompts) versus relative single-image A800 latency across uniform step reduction, TeaCache, TaylorSeer, tuned analytic grids, fixed loop depth, loop-only schedules, \onlinegate{}, and \method{}.}
  \label{fig:pareto}
  \vspace{-4pt}
\end{figure*}

\Cref{tab:optloop-frontier} and \cref{fig:pareto} compare \method{} against all baseline families from $5.9\%$ to $100\%$ latency. While GenEval scores remain close above $50\%$ latency, practical $4\text{--}10\times$ speedups expose structural weaknesses across competing approaches. Uniform step reduction degrades sharply because wide initial Euler strides skip the curvature spike near $t\approx 0$. Analytic grids such as \texttt{SD3-Shift} and \texttt{U-Cosine} shift steps toward the endpoints heuristically, but remain blind to the model's measured error curve and suffer noticeable perceptual drift. Online caching with TeaCache pays an irreducible $167$\,ms per-image \texttt{blk0} probe floor while myopic step-by-step thresholding accumulates trajectory drift across long skips. TaylorSeer avoids probing via linear forecasting, yet linear extrapolation overshoots strongly curved pixel-space endpoints as intervals widen. Loop-only schedules keep every step active and therefore pay the $37.6\%$ fixed non-loop floor across flat middle steps, incurring worse LPIPS than joint skipping at much higher latency.

By contrast, \method{} places active full-depth evaluations at the measured U-shaped endpoints and bridges the flat middle plateau with zero-cost velocity reuse solved globally by Markov DP. Two representative points illustrate this advantage. At $4.08\times$ speedup (25\% latency), \method{} reaches $87.16\%$ GenEval (matching full-depth $86.89\%$) with LPIPS $0.0428$, beating both TeaCache and TaylorSeer in speed, accuracy, and fidelity. At $9.93\times$ speedup (10\% latency), \method{} still holds $86.31\%$ GenEval (LPIPS $0.1512$), whereas TeaCache falls to $78.16\%$ and TaylorSeer collapses to $32.18\%$. Paired bootstrap tests over all 2,164 held-out images confirm every gain excludes zero (for example, $+1.29$\,pp over TeaCache at 15\% latency and $+8.60$\,pp at 10\%).

Once temporal redundancy saturates at $5.9\%$ latency ($16.9\times$ speedup), pure step skipping cannot drop further steps without under-sampling steep endpoints. Consistent with \cref{sec:phase}, \method{} automatically trades full depth on selected steps for shallow loops ($k\in\{1,2\}$) to purchase extra anchor timesteps, improving GenEval over step-only DP by $+3.10$\,pp ($[+1.25,+4.71]$) while cutting LPIPS by $0.0705$ at matched runtime.

\subsection{Ablations, Stability, and Zero-Shot Transfer}
\label{sec:ablations}

\paragraph{Endpoint weighting validates U-shaped sensitivity.}
Comparing default uniform weights ($\alpha_i=1$) against prediction weights ($\alpha_i=s_{t_{i-1}}$) at 15\% latency in \cref{tab:optloop-frontier} tests whether the late-stage rise in velocity error reflects genuine sensitivity or merely $1/s_t$ scaling. Removing $1/s_t$ downweights late timesteps and shifts almost all active budget to early noise levels, leaving fine detail refinement near $t\to 1$ under-resolved. As a result, prediction weighting degrades both perceptual fidelity (LPIPS $0.1453$ vs.\ $0.0885$, paired $\Delta=-0.0568$) and GenEval accuracy ($85.92\%$ vs.\ $86.59\%$). Uniform velocity weighting preserves both high-curvature endpoints with no extra hyperparameters.

\paragraph{Why 12 unlabeled prompts suffice.}
Because timestep and lag structure accounts for over $92\%$ of cache-error variance in \cref{sec:mechanism}, the optimal schedule reflects the backbone architecture and noise schedule rather than prompt content. Evaluating five disjoint 12-prompt subsets against a 60-prompt oracle confirms this invariance, with every subset staying within $0.44\text{--}0.74\%$ of the oracle objective and yielding virtually identical held-out fidelity ($\text{LPIPS}=0.0879\pm 0.0036$ at 15\% latency). Calibration saturates by $8\text{--}12$ prompts, and the one-time $99.1$\,s profiling cost pays for itself after 24 generated images at 15\% latency.

\paragraph{Zero-shot transfer across CFG scales and benchmarks.}
\Cref{tab:cfg_dpg} tests reusing the exact CFG=6.0 schedule without re-calibration on unseen guidance scales and dense multi-object prompts in DPG-Bench. Across $\mathrm{CFG}\in\{4,8\}$, \method{} lowers LPIPS by $5\text{--}34\times$ over matched uniform reduction because changing guidance scale rescales velocity magnitude without shifting where trajectory curvature concentrates. On full DPG-Bench, the same 15\%-latency schedule reaches $86.28$, improving on uniform \texttt{T=15} ($77.43$) and even surpassing the $3.3\times$ slower \texttt{T=50} baseline ($86.13$), while 50\% latency stays within $0.14$\,pp of full depth. Four additional benchmarks in \cref{sec:appendix-qualitative} confirm this trend.

\begin{table}[t]
\centering
\caption{\textbf{Zero-shot transfer across guidance scales ($\mathrm{CFG}\in\{4,8\}$, 32 held-out prompts) and same-seed full DPG-Bench ($1{,}065\times 4$)} reusing the exact CFG=6.0 Looped-DiT schedule without re-calibration. Best reduced-latency result per tier in \textbf{bold}.}
\label{tab:cfg_dpg}
\scriptsize
\setlength{\tabcolsep}{2.0pt}
\begin{tabular}{@{}lrrrrrr@{}}
\toprule
 & & \multicolumn{2}{c}{CFG=4.0} & \multicolumn{2}{c}{CFG=8.0} & \multicolumn{1}{c}{DPG-Bench} \\
\cmidrule(lr){3-4}\cmidrule(lr){5-6}\cmidrule(l){7-7}
Method & Lat. & LPIPS $\downarrow$ & PSNR $\uparrow$ & LPIPS $\downarrow$ & PSNR $\uparrow$ & Overall $\uparrow$ \\
\midrule
Full ($T{=}100$) & 100\% & 0.0000 & $\infty$ & 0.0000 & $\infty$ & 86.89 \\
\midrule
Uniform ($T{=}50$) & 50\% & 0.1589 & 21.48 & 0.2828 & 16.55 & 86.13 \\
\rowcolor{adaptblue}
\method{} (50\%) & 50\% & \textbf{0.0047} & \textbf{42.44} & \textbf{0.0148} & \textbf{37.53} & \textbf{86.75} \\
\midrule
Uniform ($T{=}25$) & 25\% & 0.3006 & 17.36 & 0.5853 & 11.34 & 82.66 \\
\texttt{U-Cosine} ($M{=}25$) & 25\% & \multicolumn{1}{c}{--} & \multicolumn{1}{c}{--} & \multicolumn{1}{c}{--} & \multicolumn{1}{c}{--} & \textbf{86.75} \\
\rowcolor{adaptblue}
\method{} (25\%) & 25\% & \textbf{0.0345} & \textbf{32.23} & \textbf{0.0587} & \textbf{28.35} & 86.54 \\
\midrule
Uniform ($T{=}15$) & 15\% & 0.4580 & 14.73 & 0.6633 & 10.73 & 77.43 \\
\texttt{SD3-Shift} ($s{=}8$) & 15\% & \multicolumn{1}{c}{--} & \multicolumn{1}{c}{--} & \multicolumn{1}{c}{--} & \multicolumn{1}{c}{--} & 85.69 \\
\rowcolor{adaptblue}
\method{} (15\%) & 15\% & \textbf{0.0778} & \textbf{26.71} & \textbf{0.1327} & \textbf{22.90} & \textbf{86.28} \\
\bottomrule
\end{tabular}
\end{table}

\subsection{Cross-Backbone Generalization and Support Limits}
\label{sec:transfer}

\begin{table}[t]
\centering
\caption{\textbf{Cross-backbone validation on Surjo-Image and SDXSv3} (64 held-out prompts, paired seeds, single A100 40\,GB GPU; * denotes automatic hybrid $\{0,1,2\}$ depth activation; best per matched latency tier in \textbf{bold}).}
\label{tab:transfer}
\scriptsize
\renewcommand{\arraystretch}{0.86}
\setlength{\tabcolsep}{2.3pt}
\begin{tabular}{@{}lrrrrrr@{}}
\toprule
Backbone / Method & Lat.\ (\%) & Time & LPIPS $\downarrow$ & PSNR $\uparrow$ & SSIM $\uparrow$ & CLIP-T \\
\midrule
\multicolumn{7}{@{}l}{\textcolor{subheadgray}{\textit{Surjo-Image ($T{=}50, K_{\max}{=}2, c_{\mathrm{fix}}{=}0.638$, prof.\ 56.7\,s)}}} \\
Original ($T{=}50, K{=}2$) & 100.0 & 2.61s & 0.0000 & $\infty$ & 1.0000 & 21.24 \\
Loop-Only \method{} & 92.4 & 2.41s & 0.0014 & 41.05 & 0.9967 & 21.28 \\
Uniform ($T{=}50, K{=}1$) & 81.6 & 2.13s & 0.1381 & 19.14 & 0.8592 & 20.96 \\
\addlinespace[1.5pt]
Uniform ($T{=}25, K{=}2$) & 50.0 & 1.30s & 0.0989 & 21.56 & 0.9034 & 20.83 \\
TeaCache ($\text{th}{=}0.14$) & \textbf{49.9} & \textbf{1.30s} & 0.0273 & 28.72 & 0.9702 & 21.13 \\
TaylorSeer ($N{=}2$) & 51.4 & 1.34s & 0.0705 & 23.31 & 0.9305 & 20.70 \\
\rowcolor{adaptblue}
\method{} (Joint, 50\%) & 50.6 & 1.32s & \textbf{0.0057} & \textbf{37.16} & \textbf{0.9935} & \textbf{21.22} \\
\addlinespace[1.5pt]
Uniform ($T{=}15, K{=}2$) & 30.6 & 0.80s & 0.1840 & 17.44 & 0.8215 & 20.36 \\
TeaCache ($\text{th}{=}0.38$) & 24.5 & 0.64s & 0.1301 & 19.58 & 0.8685 & 20.42 \\
TaylorSeer ($N{=}5$) & \textbf{24.3} & \textbf{0.63s} & 0.2336 & 15.15 & 0.7490 & 20.49 \\
\rowcolor{adaptblue}
\method{} (Joint, 25\%)* & 25.4 & 0.66s & \textbf{0.0875} & \textbf{22.40} & \textbf{0.9136} & \textbf{21.08} \\
\midrule
\multicolumn{7}{@{}l}{\textcolor{subheadgray}{\textit{SDXSv3 ($T{=}28, K_{\max}{=}2, c_{\mathrm{fix}}{=}0.175$, prof.\ 74.1\,s)}}} \\
Original ($T{=}28, K{=}2$) & 100.0 & 4.20s & 0.0000 & $\infty$ & 1.0000 & 23.11 \\
Loop-Only \method{} & 81.8 & 3.44s & 0.0897 & 26.28 & 0.9495 & 22.49 \\
Uniform ($T{=}28, K{=}1$) & 63.2 & 2.66s & 0.3995 & 13.91 & 0.7811 & 20.25 \\
\addlinespace[1.5pt]
Uniform ($T{=}14, K{=}2$) & 55.7 & 2.34s & 0.0960 & 23.65 & 0.9476 & 22.90 \\
TeaCache ($\text{th}{=}0.24$) & 61.6 & 2.59s & 0.0878 & 24.30 & 0.9520 & 23.02 \\
TaylorSeer ($N{=}2$) & 58.6 & 2.46s & 0.0755 & 25.56 & 0.9586 & \textbf{23.26} \\
\rowcolor{adaptblue}
\method{} (Joint, 50\%) & \textbf{55.3} & \textbf{2.32s} & \textbf{0.0232} & \textbf{33.73} & \textbf{0.9876} & 23.25 \\
\addlinespace[1.5pt]
Uniform ($T{=}10, K{=}2$) & 42.6 & 1.79s & 0.1664 & 20.18 & 0.9089 & 22.68 \\
TeaCache ($\text{th}{=}0.42$) & 43.4 & 1.82s & 0.1599 & 20.43 & 0.9130 & 22.70 \\
TaylorSeer ($N{=}3$) & 42.6 & 1.79s & 0.2034 & 18.39 & 0.8845 & \textbf{23.21} \\
\rowcolor{adaptblue}
\method{} (Joint, 35\%)* & \textbf{41.3} & \textbf{1.73s} & \textbf{0.0598} & \textbf{28.20} & \textbf{0.9708} & 23.17 \\
\bottomrule
\end{tabular}
\end{table}

\Cref{tab:transfer} and \cref{fig:cross_backbone} evaluate how \method{} adapts to backbones with opposite fixed overhead structures, step counts, and resolutions. On Surjo-Image, heavy non-loop blocks ($c_{\mathrm{fix}}=0.638$) leave loop-only truncation with only a $7.6\%$ latency saving because cutting shared loops barely reduces step runtime. Joint \method{} bypasses this floor via temporal skipping, reaching LPIPS $0.0057$ at $2.0\times$ speedup compared with $0.0273$ for TeaCache, $0.0705$ for TaylorSeer, and $0.0989$ for uniform reduction; at $3.9\times$ speedup it activates hybrid depth ($0.0875$) and still outperforms TeaCache ($0.1301$), TaylorSeer ($0.2336$), and $2\times$ slower uniform \texttt{T=25}. On SDXSv3, fixed overhead is far smaller ($c_{\mathrm{fix}}=0.175$) and the baseline already uses short trajectories ($T=28$), yet naive loop reduction still harms prompt alignment and collapses perceptual quality ($K=1$ LPIPS $0.3995$). Joint \method{} lowers LPIPS to $0.0232$ at $1.8\times$ speedup (vs.\ $0.0755$ for TaylorSeer and $0.0878$ for TeaCache) and enters the mixed-depth regime earlier at $2.4\times$ speedup ($0.0598$ vs.\ $0.1599$ for TeaCache and $0.2034$ for TaylorSeer) while preserving CLIP-T, mirroring the $c_{\mathrm{fix}}$-dependent boundary in \cref{sec:phase} and avoiding the drift of myopic probing and linear extrapolation on short schedules.

Conversely, DyLoMo-DiT-B~\cite{dylomo2026} marks the boundary of reallocation after training. Because pretraining binds its fixed \texttt{PassSchedule((500,), (3, 1))} with $1/r$ scaling for loop count $r$ to a hard noise-level switch, probing out-of-distribution depth ($r=2$) or reallocating even within $\mathcal{K}_{\mathrm{train}}=\{1,3\}$ raises 5,000-sample ImageNet FID from $25.24$ to $37.16\text{--}38.28$, as detailed in \cref{sec:appendix-controls}. Reallocation after training therefore requires loop depth to stay decoupled from fixed noise intervals.

\subsection{Limitations}
\label{sec:limitations}

First, released looped diffusion backbones remain shallow ($K_{\max}\le 4$) with substantial fixed overhead, so validating wider mixed-depth gains on deeper checkpoints with smaller $c_{\mathrm{fix}}$ is an important next step. Second, checkpoints that hard-couple loop counts to fixed noise segments (DyLoMo-DiT-B) restrict reallocation after training, motivating decoupled depth supervision during pretraining. Third, extending our offline Markov DP to adaptive ODE solvers or lightweight prompt conditioning remains open future work.

\section{Conclusion}
\label{sec:conclusion}

We introduce \method{}, a training-free offline scheduler unifying step skipping and loop depth for looped diffusion transformers. Guided by measured latencies and a discrete ODE error bound, \method{} profiles truncation and cache errors from 12 unlabeled prompts in 99\,s and solves an exact Markov dynamic program in 0.2\,s on CPU to yield a static $O(1)$ lookup table without online computation. Fixed overhead outside the loop and straight middle trajectories make skipping incur $5\text{--}15\times$ less error per millisecond than loop truncation at moderate budgets, while mixed depth activates when tight budgets leave few active steps. Across GenEval, DPG-Bench, unseen CFG scales, Surjo-Image, and SDXSv3, \method{} achieves $4\text{--}10\times$ speedups and $2\text{--}30\times$ lower LPIPS than matched baselines.

\clearpage
\bibliography{main}
\bibliographystyle{icml2027}

\clearpage
\appendix
\twocolumn[
  \begin{center}
    \rule{\textwidth}{1pt}
    \vskip 0.1in
    {\Large\bf Appendix}
    \vskip 0.08in
    \rule{\textwidth}{1pt}
  \end{center}
  \vskip 0.2in
]
\section{Theory and Exact Markov Allocation}
\label{sec:appendix-theory}

\paragraph{Proof of \cref{prop:ode_bound}.}
Both trajectories start at the same initial noise, $x_0=x_0^\star$. Suppress text conditioning and write $v_i(x;k)=v_\theta(x,t_{i-1};k)$ and $v_i^\star=v_i(x_{i-1}^\star;K_{\max})$. Let $\delta_i=\mathbb{E}\|x_i-x_i^\star\|_2$ with $\delta_0=0$, and define the running maximum $\bar{\delta}_i=\max_{0\le m\le i}\delta_m$. We analyze both action types at step $i\ge 1$.

\emph{Case 1: Active step ($a_i=k\in\mathcal{K}_{\mathrm{train}}$).}
Adding and subtracting $\Delta t_i v_i(x_{i-1}^\star;k)$ in $x_i-x_i^\star = (x_{i-1}-x_{i-1}^\star) + \Delta t_i(v_i(x_{i-1};k)-v_i^\star)$ and applying the triangle inequality with the $L_i$-Lipschitz assumption yields
\begin{align}
  \|x_i-x_i^\star\|_2
  &\le \|x_{i-1}-x_{i-1}^\star\|_2 + \Delta t_i L_i \|x_{i-1}-x_{i-1}^\star\|_2 \nonumber\\
  &\quad + \Delta t_i \|v_i(x_{i-1}^\star;k)-v_i^\star\|_2.
\end{align}
Taking expectations gives $\delta_i \le (1+L_i\Delta t_i)\delta_{i-1} + \Delta t_i e_i^{\mathrm{act}}(k) \le (1+\bar{L}_i\Delta t_i)\bar{\delta}_{i-1} + \Delta t_i e_i^{\mathrm{act}}(k)$ with $\bar{L}_i=L_i$.

\emph{Case 2: Skipped / velocity-reuse step ($a_i=0$ with lag $\Delta_i\ge 1$ and anchor $j=i-\Delta_i$, depth $k_{\mathrm{last}}=a_j$).}
The scheduled trajectory applies the cached velocity $v_j(x_{j-1};k_{\mathrm{last}})$. Adding and subtracting $\Delta t_i v_j(x_{j-1}^\star;k_{\mathrm{last}})$ yields
\begin{align}
  \|x_i-x_i^\star\|_2
  &\le \|x_{i-1}-x_{i-1}^\star\|_2 \nonumber\\
  &\quad + \Delta t_i \|v_j(x_{j-1};k_{\mathrm{last}})-v_j(x_{j-1}^\star;k_{\mathrm{last}})\|_2 \nonumber\\
  &\quad + \Delta t_i \|v_j(x_{j-1}^\star;k_{\mathrm{last}})-v_i^\star\|_2 \nonumber\\
  &\le \|x_{i-1}-x_{i-1}^\star\|_2 + \Delta t_i L_j \|x_{j-1}-x_{j-1}^\star\|_2 \nonumber\\
  &\quad + \Delta t_i \|v_j(x_{j-1}^\star;k_{\mathrm{last}})-v_i^\star\|_2.
\end{align}
Taking expectations and noting that both $\delta_{i-1}\le \bar{\delta}_{i-1}$ and $\delta_{j-1}\le \bar{\delta}_{i-1}$ (since $j-1<i-1$) gives
\begin{equation}
  \delta_i \le (1 + \bar{L}_i\Delta t_i)\bar{\delta}_{i-1} + \Delta t_i e_i^{\mathrm{cache}}(\Delta_i,k_{\mathrm{last}}),
\end{equation}
with $\bar{L}_i=L_{i-\Delta_i}$. Because the right-hand side is at least $\bar{\delta}_{i-1}$, the monotone upper sequence satisfies $\bar{\delta}_i \le (1+\bar{L}_i\Delta t_i)\bar{\delta}_{i-1} + \Delta t_i e_i(a_i,\Delta_i,k_{\mathrm{last}})$ for every $i=1,\ldots,T$ with $\bar{\delta}_0=0$. Unrolling from $i=1$ to $T$ proves \cref{eq:ode_bound}.

\paragraph{Optimality of the exact Markov dynamic program.}
For fixed nonnegative weights $\alpha_i$, measured integer latency costs $c(k)\in\mathbb{Z}_{\ge 0}$, and maximum skip run $R_{\max}$, let $F_i(b,r,k_l)$ denote the minimum calibrated objective among feasible schedules on steps $1..i$ that spend exactly latency $b$, end with $r$ consecutive skips ($r=0$ when step $i$ is active), and have last active depth $k_l\in\mathcal{K}_{\mathrm{train}}$. Since step $1$ must be active, $F_1(c(k),0,k)=\alpha_1\hat{e}_1^{\mathrm{act}}(k)$ and $+\infty$ elsewhere. Any optimal prefix for state $(i,b,0,k)$ transitions from an optimal state $(i-1,b-c(k),r',k'_l)$ over all $(r',k'_l)$, yielding \cref{eq:dp_active}. Likewise, any optimal prefix for state $(i,b,r,k_l)$ with $r\ge 1$ transitions from $(i-1,b-c(0),r-1,k_l)$, yielding \cref{eq:dp_skip}. By induction on $i$, minimizing $F_T(b,r,k_l)$ over all reachable $b\le B_{\mathrm{lat}}$, $r\in\{0,\ldots,R_{\max}\}$, and $k_l\in\mathcal{K}_{\mathrm{train}}$ recovers a globally optimal schedule for the calibrated Markov surrogate regardless of error non-convexity or non-contiguous $\mathcal{K}_{\mathrm{train}}$.

Vectorizing transitions over $b\in\{0,\ldots,B_{\mathrm{lat}}\}$ executes in $O(TB_{\mathrm{lat}}R_{\max}|\mathcal{K}_{\mathrm{train}}|^2)$ time and $O(TB_{\mathrm{lat}}R_{\max}|\mathcal{K}_{\mathrm{train}}|)$ backpointer memory ($0.09\text{--}0.25$\,s in NumPy for $T=100, R_{\max}=35, |\mathcal{K}_{\mathrm{train}}|=4$). Multiplying all error tables by a positive constant preserves the minimizing schedule set. Proposition~\ref{prop:ode_bound} provides the additive Markov structure and error-propagation motivation rather than a tight worst-case bound. As verified in \cref{sec:ablations}, default uniform weights ($\alpha_i=1$) outperform prediction weights ($\alpha_i=s_{t_{i-1}}$) on both 4-image GenEval and perceptual fidelity.

\section{Implementation, Timing, and Evaluation Protocols}
\label{sec:appendix-implementation}

\paragraph{Calibration and evaluation protocols.}
For Looped-DiT B/16, calibration uses the first 12 unlabeled GenEval prompts (\texttt{idx 0..11}, seeds $1000m$, no evaluator access). One rollout at full depth ($T=100$, CFG 6.0) decodes intermediate depths $k\in\{1,2,3,4\}$ and maintains a velocity ring buffer ($R_{\max}=35$), accumulating both $\hat{e}_i^{\mathrm{act}}$ and $\hat{e}_i^{\mathrm{cache}}$ in $99.1$\,s on one A800 GPU. Main GenEval evaluations report the 541 held-out prompts (\texttt{idx 12..552}, $2,164$ images) alongside all 553 prompts ($2,212$ images).

All Looped-DiT B/16 arms share one NVIDIA A800-SXM4-40GB GPU, \texttt{bfloat16} autocast, generation batch size \texttt{bs=8}, exclusive timing after warmup (\texttt{bs=1} and \texttt{bs=8}), and paired seeds $\text{seed}=1000m+100000s$ for prompt index $m\in\{0,\ldots,552\}$ and sample index $s\in\{0,\ldots,3\}$. Perceptual fidelity against \texttt{Fixed\_T100\_N4} uses LPIPS-Alex~\cite{zhang2018lpips}, PSNR, $11\times 11$ SSIM, CLIP ViT-L/14 image and prompt cosine (CLIP-I, CLIP-T$\times 100$), and 768-D CLIP-FID on the saved PNGs. Paired 95\% CIs use 5,000 bootstrap resamples over the 2,164 held-out images.

Full DPG-Bench generates $1,065\times 4$ images ($2\times 2$ grids) per arm with identical seeds $\text{seed}=1000m+s$ on A800 GPUs. Cross-backbone validation on Surjo-Image and SDXSv3 profiles 12 unlabeled prompts on one A100 40\,GB GPU and evaluates 64 held-out GenEval prompts (\texttt{idx 100..163}) with paired seeds, summarized in \cref{tab:transfer-configs}. DyLoMo-DiT-B retains its native sampler for the probes in \cref{sec:transfer}.

\begin{table}[!htb]
\centering
\caption{Sampling and architectural parameters of the four evaluated looped backbones, including measured non-loop overhead fraction $c_{\mathrm{fix}}$ and single-pass 12-prompt profiling time.}
\label{tab:transfer-configs}
\scriptsize
\setlength{\tabcolsep}{3.0pt}
\resizebox{\columnwidth}{!}{%
\begin{tabular}{@{}lcccccc@{}}
\toprule
Backbone & Res. & $T$ & $\mathcal{K}_{\mathrm{train}}$ & CFG & $c_{\mathrm{fix}}$ & Prof.\ (s) \\
\midrule
Looped-DiT B/16 & $512^2$ & 100 & $\{1,2,3,4\}$ & 6.0 & 0.376 & 99.1 \\
Surjo-Image & $256^2$ & 50 & $\{1,2\}$ & 3.0 & 0.638 & 56.7 \\
SDXSv3 & $1024^2$ & 28 & $\{1,2\}$ & 4.5 & 0.175 & 74.1 \\
DyLoMo-DiT-B & $256^2$ & 250 & $\{1,3\}$ & 1.5 & -- & 112.0 \\
\bottomrule
\end{tabular}}
\end{table}

\paragraph{Baselines.}
At matched active step count $M$ with normalized grid index $u_j=j/M$ ($j=0,\ldots,M$), we compare uniform spacing $t_j=u_j$, shifted rectified-flow grids \texttt{SD3-Shift}$(s)$~\cite{esser2024scaling} with $t_j=u_j/(s-(s-1)u_j)$ (sweeping shift $s\in\{3,5,8\}$ and reporting the best per budget), symmetric \texttt{U-Cosine} $t_j=\tfrac{1}{2}(1-\cos(\pi u_j))$, and \texttt{U-Power}$(p)$ $t_j=\tfrac{1}{2}(2u_j)^p$ for $u_j\le\tfrac{1}{2}$ (mirrored for $u_j>\tfrac{1}{2}$, exponent $p\in\{2,3\}$).

Because Looped-DiT B/16 lacks an explicit \texttt{adaLN} timestep embedder, we compare candidate TeaCache~\cite{liu2025teacache} probes ($x_t$, patch embedding, \texttt{norm1}, and first DoubleStreamBlock output \texttt{blk0}) on the 12 calibration prompts and select \texttt{blk0} ($R^2=0.635$, Spearman $0.780$ vs.\ $R^2\le 0.19$ for earlier probes). We sweep $\text{th}\in\{0.06, 0.16, 0.35, 0.45, 0.90\}$ with active endpoints and time full latency including the $167.4$\,ms \texttt{blk0} probe floor and batched divergence (\texttt{bs=8} speedups $3.26\times$/$5.79\times$/$8.02\times$ vs.\ \method{} $4.0\times$/$6.7\times$/$9.9\times$). On Surjo-Image and SDXSv3, which include explicit timestep modulation, TeaCache uses the canonical modulated first-block input calibrated with a fourth-order polynomial on the same 12 prompts. For TaylorSeer~\cite{liu2025taylorseer}, we sweep $O\in\{1,2\}$ and warmup steps on the 12 calibration prompts and report the strongest $O=1$ configuration per latency tier ($\text{fe}\in\{3,5,7,8\}$ on Looped-DiT B/16, $\text{fe}=3$ on Surjo-Image, and $\text{fe}=2$ on SDXSv3). Schedules, profiling scripts, and DP code will be released upon publication.

\section{Supporting Diagnostics and Controls}
\label{sec:appendix-diagnostics}

\subsection{Parameterization Checks and Residual Reuse}
\label{sec:appendix-calibration}

To verify that the U-shaped truncation error in \cref{sec:mechanism} is not merely an artifact of $1/s_t$ scaling ($s_t=\max(1-t,0.05)$), we inspect the $s_t$-free relative error $\|v_1-v_4\|_2/\|v_4\|_2\equiv\|\hat{x}_1-\hat{x}_4\|_2/\|\hat{x}_4-x_t\|_2$ across five disjoint 12-prompt sets spanning GenEval, DPG-Bench, and PRISM-Bench. Every set preserves 96--100 non-convex steps and a steeper relative U-shape ($4.1\times$ early and $6.1\text{--}7.2\times$ late), while raw $\hat{x}_0$ error also ticks upward over $t\in[0.95,0.99]$ where $s_t\equiv 0.05$ is constant. Because timestep accounts for $95.27\%$ of scale-normalized variance across these domains (Spearman correlation $0.957\text{--}0.996$), disjoint slices produce consistent schedules (within $1.01\%$ objective gap cross-domain).

Since a full-depth anchor step computes all intermediate loop states $h_0,\ldots,h_4$ at no extra cost, we also tested hidden-space loop-residual reuse $C_\theta(h_k(x_t)+(h_4-h_k)(x_{t-\Delta}))$ across $k\in\{0,1,2,3\}$. Although residual injection reduces active velocity error by $2.7\text{--}3.6\times$ relative to naive truncation, it still executes preamble and decoding blocks ($c_{\mathrm{fix}}=37.6\%$). Pure velocity skipping ($k=0$, $0\%$ latency) therefore still incurs far less error per millisecond saved across $B_{\mathrm{lat}}\ge 10\%$, confirming that the non-loop latency floor governs the tradeoff.

\subsection{Online Baseline and Depth-Coupling Controls}
\label{sec:appendix-controls}

Our training-free online baseline (\onlinegate{}) analyzed in \cref{sec:mechanism} applies the frozen output head $P_\theta$ to intermediate image tokens $h_k^{\mathrm{img}}$ at each loop iteration $k$ to form clean estimate $\tilde{x}_k = P_\theta(h_k^{\mathrm{img}})$ and velocity estimate $\tilde{v}_k = (\tilde{x}_k - x_t) / s_t$. Using exit thresholds $(\tau_0, \tau_v, \tau_\rho)$ and numerical stability constant $\epsilon$, it exits at $k=1$ if $q_1 = \|\tilde{x}_1 - x_t\|_2 / (\|x_t\|_2 + \epsilon) \le \tau_0$, and for $k \ge 2$ if both
\begin{align}
  r_k &= \frac{\|\tilde{v}_k - \tilde{v}_{k-1}\|_2}{\|\tilde{v}_{k-1}\|_2 + \epsilon} \le \tau_v, \\
  \rho_k &= \frac{\|h_k^{\mathrm{img}} - h_{k-1}^{\mathrm{img}}\|_2}{\|h_{k-1}^{\mathrm{img}} - h_{k-2}^{\mathrm{img}}\|_2 + \epsilon} \le \tau_\rho,
\end{align}
hold simultaneously on both CFG branches, with default $(\tau_0, \tau_v, \tau_\rho, \epsilon) = (1.20, 0.04, 0.95, 10^{-6})$ and all timings including probe overhead. On 426 held-out GenEval prompts at identical compute (109,428 rounds), a static timestep-only schedule and a depth-shuffled control pass 368 and 370 prompts compared with 368 for \onlinegate{}, while saving $0.16$\,s/image by eliminating probes.

For the depth-coupling control, DyLoMo-DiT-B~\cite{dylomo2026} trains exclusively with \texttt{PassSchedule((500,), (3, 1))} and explicit $1/r$ layer scaling. On 5,000 ImageNet samples ($256^2$, $T=250$, CFG 1.5), the native schedule achieves FID $25.24$. Evaluating out-of-distribution depth $r=2$ raises FID to $37.16$, while shifting the transition point ($t=400$, FID $39.36$) or reallocating within $\mathcal{K}_{\mathrm{train}}=\{1,3\}$ (\method{} $B=450$, FID $38.28$) also degrades quality because feature norms remain tied to the training switch.

\section{Per-Task Results, Curves, and Visuals}
\label{sec:appendix-qualitative}

\begin{figure*}[t]
  \centering
  \includegraphics[width=0.84\textwidth]{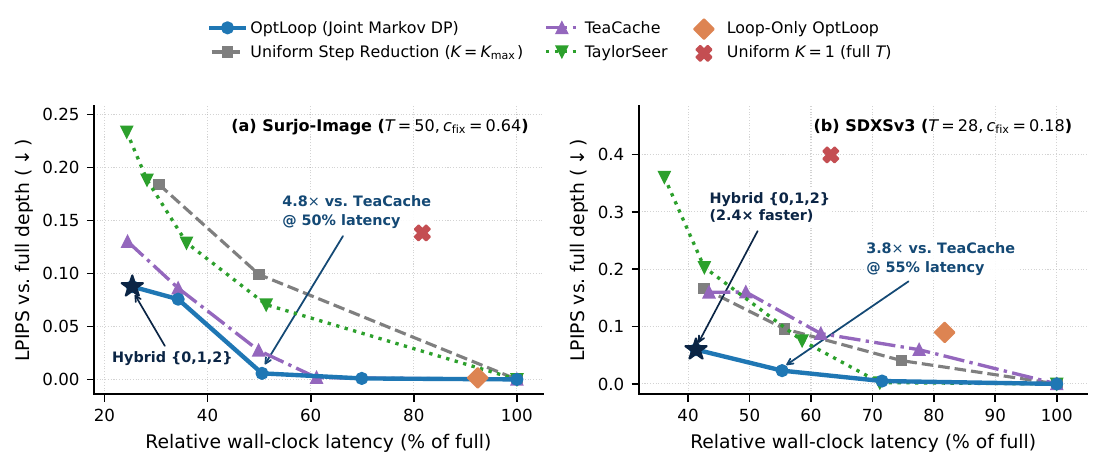}
  \vspace{-5pt}
  \caption{\textbf{Cross-backbone LPIPS and latency curves on Surjo-Image and SDXSv3.} Perceptual distance (LPIPS $\downarrow$, 64 held-out prompts) vs.\ relative A100 latency; stars indicate mixed-depth schedules.}
  \label{fig:cross_backbone}
  \vspace{-3pt}
\end{figure*}

\Cref{tab:appendix-optloop-geneval} lists the six-task GenEval breakdown over all 553 prompts (4 paired images/prompt). Uniform reduction degrades most on counting and attribute binding (dropping from $75.5\%$ to $22.8\%$ on attribute binding at $T{=}10$) because wide early strides distort layout before attributes stabilize. By keeping both endpoints dense, \method{} preserves category accuracy down to $10\%$ latency and recovers counting ($+5.6$\,pp) and color ($+6.9$\,pp) over \texttt{Step-Only DP} via mixed depth at $6\%$ latency. \Cref{tab:appendix-optloop-dpg} confirms balanced DPG-Bench scores across all five categories, and \cref{fig:cross_backbone} plots the cross-backbone LPIPS and latency frontiers corresponding to \cref{tab:transfer}.

\begin{table}[!htb]
\centering
\caption{Per-task 4-image GenEval accuracy (\%) on all 553 prompts (2,212 paired images/arm; best reduced-latency per tier in \textbf{bold}).}
\label{tab:appendix-optloop-geneval}
\scriptsize
\renewcommand{\arraystretch}{0.78}
\setlength{\tabcolsep}{2.2pt}
\begin{tabular}{@{}lrrrrrrr@{}}
\toprule
Method & Sng. & Two & Cnt. & Col. & Pos. & Attr. & All \\
\midrule
Full ($T{=}100, N{=}4$) & 100.0 & 93.2 & 80.3 & 93.4 & 79.0 & 75.5 & 86.89 \\
\midrule
TeaCache ($\text{th}{=}0.06$) & 99.7 & 92.9 & 80.0 & 92.0 & \textbf{78.8} & \textbf{77.8} & 86.86 \\
TaylorSeer ($N{=}2$) & \textbf{100.0} & \textbf{93.7} & \textbf{81.6} & 93.1 & \textbf{78.8} & 74.5 & 86.93 \\
\rowcolor{adaptblue}
\method{} (50\%) & 99.7 & \textbf{93.7} & 80.9 & \textbf{94.2} & 77.8 & 76.0 & \textbf{87.04} \\
\midrule
Uniform ($T{=}25$) & 97.8 & 90.4 & 71.6 & 83.2 & 77.8 & 71.5 & 82.05 \\
\texttt{U-Cosine} ($M{=}25$) & 99.1 & 93.4 & 77.5 & 93.6 & 78.8 & 74.5 & 86.14 \\
TeaCache ($\text{th}{=}0.16$) & \textbf{99.7} & \textbf{93.7} & 80.6 & 92.0 & 77.5 & 74.8 & 86.38 \\
TaylorSeer ($N{=}5$) & \textbf{99.7} & 92.9 & 77.8 & \textbf{93.9} & 77.5 & 73.2 & 85.84 \\
\rowcolor{adaptblue}
\method{} (25\%) & \textbf{99.7} & 93.2 & \textbf{81.3} & \textbf{93.9} & \textbf{79.3} & \textbf{75.8} & \textbf{87.17} \\
\midrule
Uniform ($T{=}15$) & 90.0 & 79.8 & 54.4 & 68.1 & 65.5 & 45.0 & 67.13 \\
\texttt{SD3-Shift} ($s{=}8$) & 99.4 & \textbf{93.7} & 78.8 & 90.7 & 77.5 & 73.5 & 85.58 \\
TeaCache ($\text{th}{=}0.35$) & 99.1 & 93.2 & \textbf{80.9} & 89.1 & 77.5 & 74.2 & 85.67 \\
TeaCache ($\text{th}{=}0.45$) & 99.4 & 92.9 & 80.0 & 89.6 & \textbf{78.2} & 72.2 & 85.41 \\
TaylorSeer ($N{=}11$) & 99.1 & 81.6 & 70.9 & 90.2 & 66.8 & 50.2 & 76.45 \\
\method{} (Pred, 15\%) & 99.1 & \textbf{93.7} & 80.0 & 90.7 & 77.8 & 74.5 & 85.95 \\
\rowcolor{adaptblue}
\method{} (15\%) & \textbf{99.7} & 93.4 & 79.1 & \textbf{94.2} & 78.0 & \textbf{75.3} & \textbf{86.60} \\
\midrule
Uniform ($T{=}10$) & 79.4 & 60.4 & 43.8 & 52.9 & 50.5 & 22.8 & 51.61 \\
\texttt{SD3-Shift} ($s{=}8$) & 98.8 & 92.2 & 76.6 & 89.1 & 77.5 & 71.8 & 84.30 \\
TeaCache ($\text{th}{=}0.90$) & 98.4 & 88.1 & 74.1 & 79.0 & 75.5 & 53.8 & 78.15 \\
TaylorSeer ($N{=}18$) & 76.6 & 27.0 & 24.7 & 45.7 & 14.8 & 5.5 & 32.38 \\
\rowcolor{adaptblue}
\method{} (10\%) & \textbf{99.4} & \textbf{93.7} & \textbf{80.9} & \textbf{91.0} & \textbf{79.3} & \textbf{73.8} & \textbf{86.33} \\
\midrule
Step-Only DP (6\%) & 97.2 & 88.9 & 69.4 & 77.9 & \textbf{76.5} & 52.0 & 76.98 \\
\rowcolor{adaptblue}
\method{} Hybrid (6\%) & \textbf{99.4} & \textbf{89.9} & \textbf{75.0} & \textbf{84.8} & 75.0 & \textbf{56.0} & \textbf{80.02} \\
\bottomrule
\end{tabular}
\end{table}

\begin{table}[t]
\centering
\caption{Same-seed DPG-Bench category breakdown (\%) across all nine methods ($1{,}065\times 4$).}
\label{tab:appendix-optloop-dpg}
\scriptsize
\renewcommand{\arraystretch}{0.80}
\setlength{\tabcolsep}{2.4pt}
\begin{tabular}{@{}lrrrrrr@{}}
\toprule
Method & Glob. & Ent. & Attr. & Rel. & Oth. & Overall \\
\midrule
Full ($T{=}100, N{=}4$) & 85.11 & 92.48 & 90.38 & 94.22 & 86.40 & 86.89 \\
\midrule
Uniform ($T{=}50$) & \textbf{87.23} & 91.79 & 89.94 & \textbf{94.52} & 86.00 & 86.13 \\
\rowcolor{adaptblue}
\method{} (50\%) & 85.11 & \textbf{92.35} & \textbf{90.26} & 94.29 & \textbf{86.40} & \textbf{86.75} \\
\midrule
Uniform ($T{=}25$) & 82.98 & 88.44 & 88.29 & 93.52 & 82.00 & 82.66 \\
\texttt{U-Cosine} ($M{=}25$) & 85.41 & \textbf{92.31} & 90.04 & \textbf{94.87} & \textbf{89.20} & \textbf{86.75} \\
\rowcolor{adaptblue}
\method{} (25\%) & \textbf{86.02} & 92.13 & \textbf{90.20} & 94.14 & 86.40 & 86.54 \\
\midrule
Uniform ($T{=}15$) & 80.55 & 85.32 & 86.12 & 92.21 & 78.40 & 77.43 \\
\texttt{SD3-Shift} ($s{=}8$) & 82.07 & 91.60 & 90.00 & 93.71 & 86.00 & 85.69 \\
\rowcolor{adaptblue}
\method{} (15\%) & \textbf{84.19} & \textbf{92.03} & \textbf{90.00} & \textbf{94.33} & \textbf{87.20} & \textbf{86.28} \\
\bottomrule
\end{tabular}
\end{table}

\begin{table}[!htb]
  \centering
  \caption{Zero-shot transfer on four disjoint benchmarks for Looped-DiT B/16 (0--100; best reduced-depth in \textbf{bold}), reusing the 12-prompt GenEval table as detailed in \cref{sec:appendix-qualitative}.}
  \label{tab:additional-benchmarks}
  \scriptsize
  \renewcommand{\arraystretch}{0.82}
  \setlength{\tabcolsep}{2.5pt}
  \begin{tabularx}{\columnwidth}{@{}>{\raggedright\arraybackslash}Xrrrr@{}}
    \toprule
    Method & PRISM & CoRe & Spatial & TIIF \\
    \midrule
    Looped-DiT ($N=4$) & 66.76 & 49.27 & 57.44 & 73.33 \\
    \onlinegate{} & 62.93 & 47.07 & 57.29 & 71.20 \\
    \midrule
    \rowcolor{adaptblue}
    \method{} ($\bar K=2.5$) & \textbf{67.06} & \textbf{49.15} & 57.25 & \textbf{73.18} \\
    \rowcolor{adaptblue}
    \method{} ($\bar K=2.0$) & 66.96 & 48.62 & \textbf{57.50} & 71.72 \\
    \rowcolor{adaptblue}
    \method{} ($\bar K=1.5$) & 64.90 & 47.30 & 57.09 & 72.69 \\
    \bottomrule
  \end{tabularx}
\end{table}

For the zero-shot benchmarks in \cref{tab:additional-benchmarks}, PRISM (700) and SpatialGenEval (1,230) use Qwen2.5-VL-72B (0 failed). CoReBench ($1,080\times 4$, 54,144 sub-questions) uses Qwen3-VL-32B-Thinking (66 and 73 unparsed for $N=4$ and \onlinegate{} vs.\ 6--10 for loop-only \method{}), and TIIF-Short uses GPT-4o on 2,532 common images.

\begin{figure*}[p]
\centering
\includegraphics[width=0.86\textwidth]{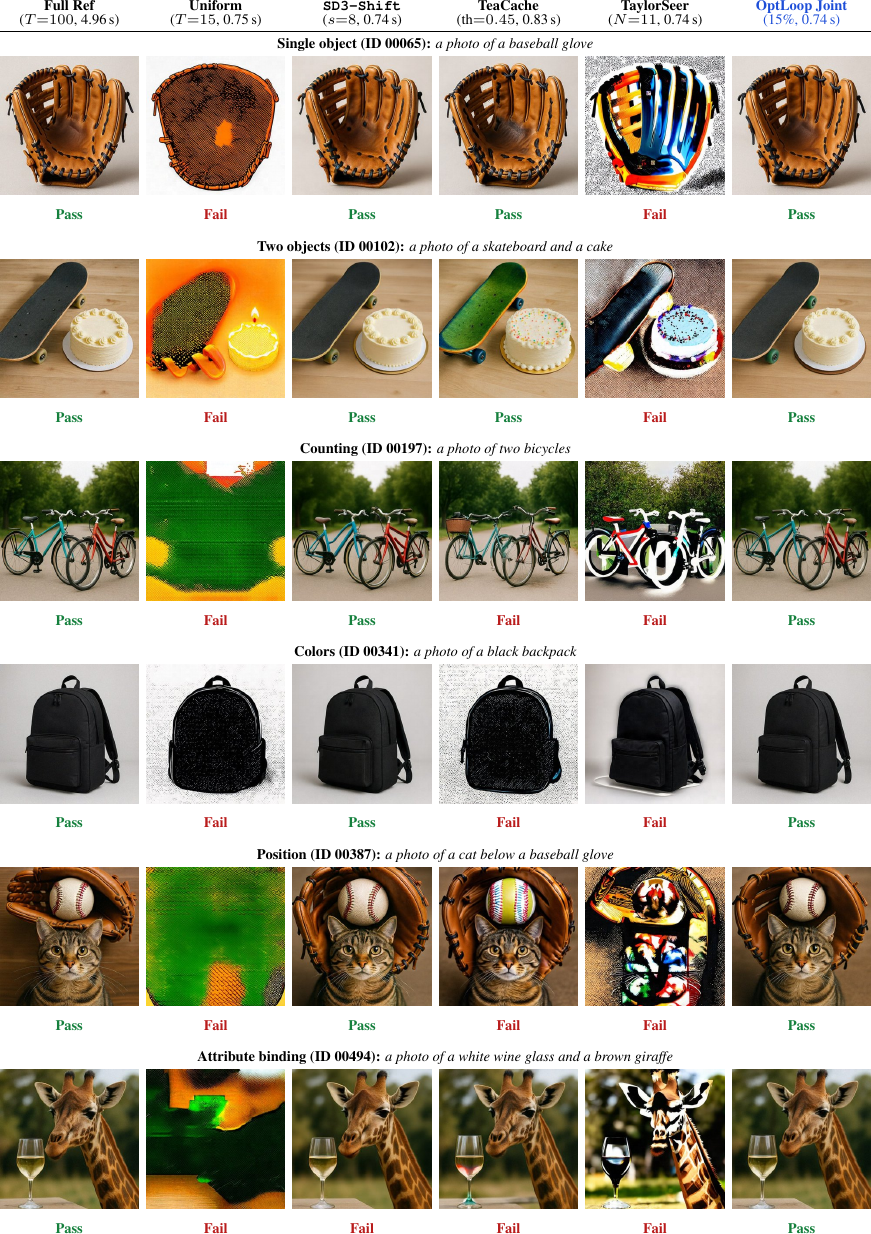}
\caption{\textbf{Matched-seed GenEval comparisons at 15\% latency ($6.7\times$ speedup).} Representative held-out prompts across all six GenEval categories with evaluator Pass/Fail verdicts.}
\label{fig:optloop-appendix-geneval-a}
\end{figure*}

\begin{figure*}[p]
\centering
\includegraphics[width=0.86\textwidth]{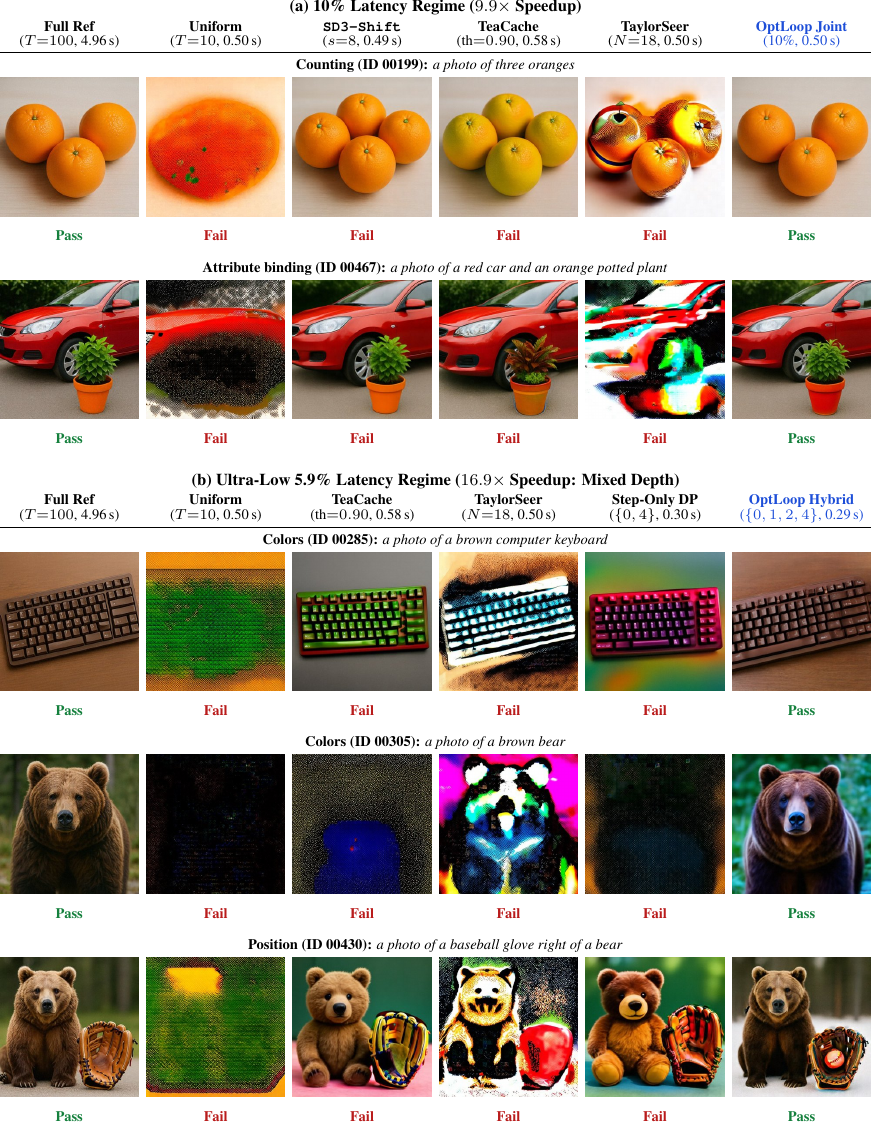}
\caption{\textbf{Matched-seed GenEval comparisons at (a) 10\% latency ($9.9\times$ speedup) and (b) 5.9\% latency ($16.9\times$ speedup, mixed depth).} Representative held-out prompts with evaluator Pass/Fail verdicts.}
\label{fig:optloop-appendix-geneval-b}
\end{figure*}

\begin{figure*}[p]
\centering
\includegraphics[width=0.86\textwidth]{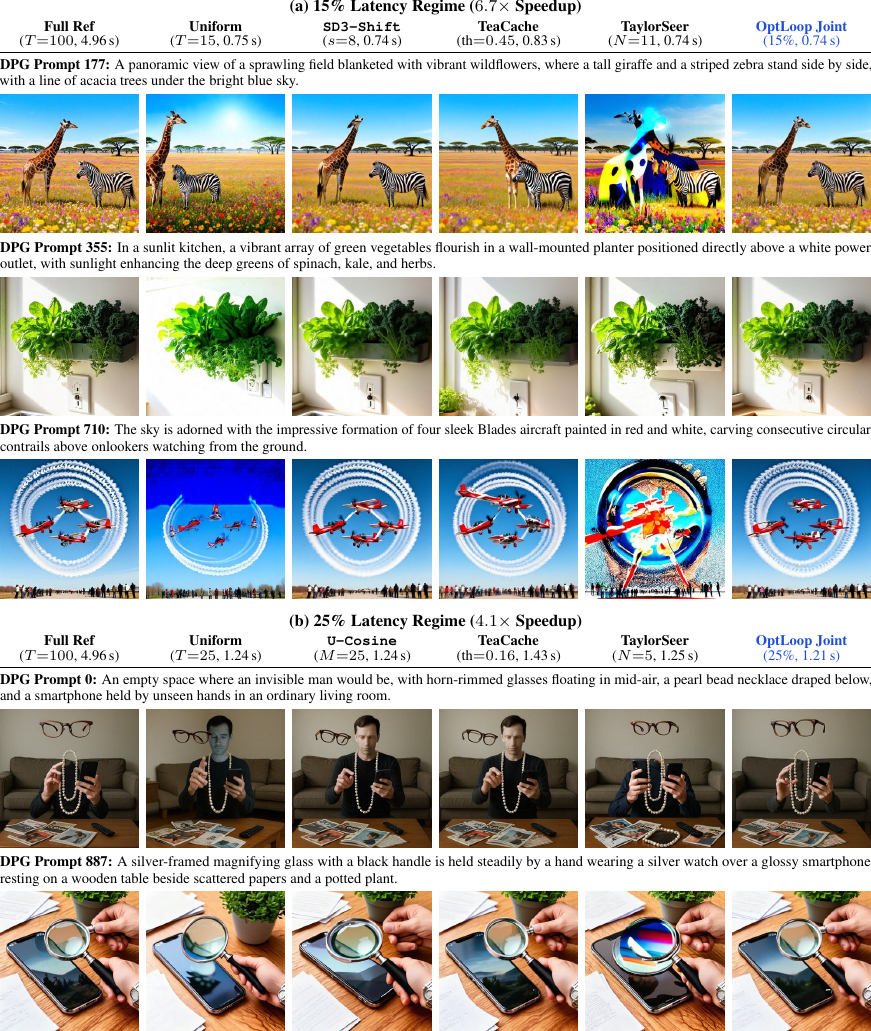}
\caption{\textbf{Same-seed DPG-Bench comparisons at (a) 15\% latency ($6.7\times$ speedup) and (b) 25\% latency ($4.1\times$ speedup).} Distinct DPG-Bench prompts (177, 355, 710, 0, 887; seed 0) reusing the 12-prompt GenEval schedule zero-shot.}
\label{fig:optloop-appendix-dpg}
\end{figure*}

\begin{figure*}[p]
\centering
\includegraphics[width=0.79\textwidth]{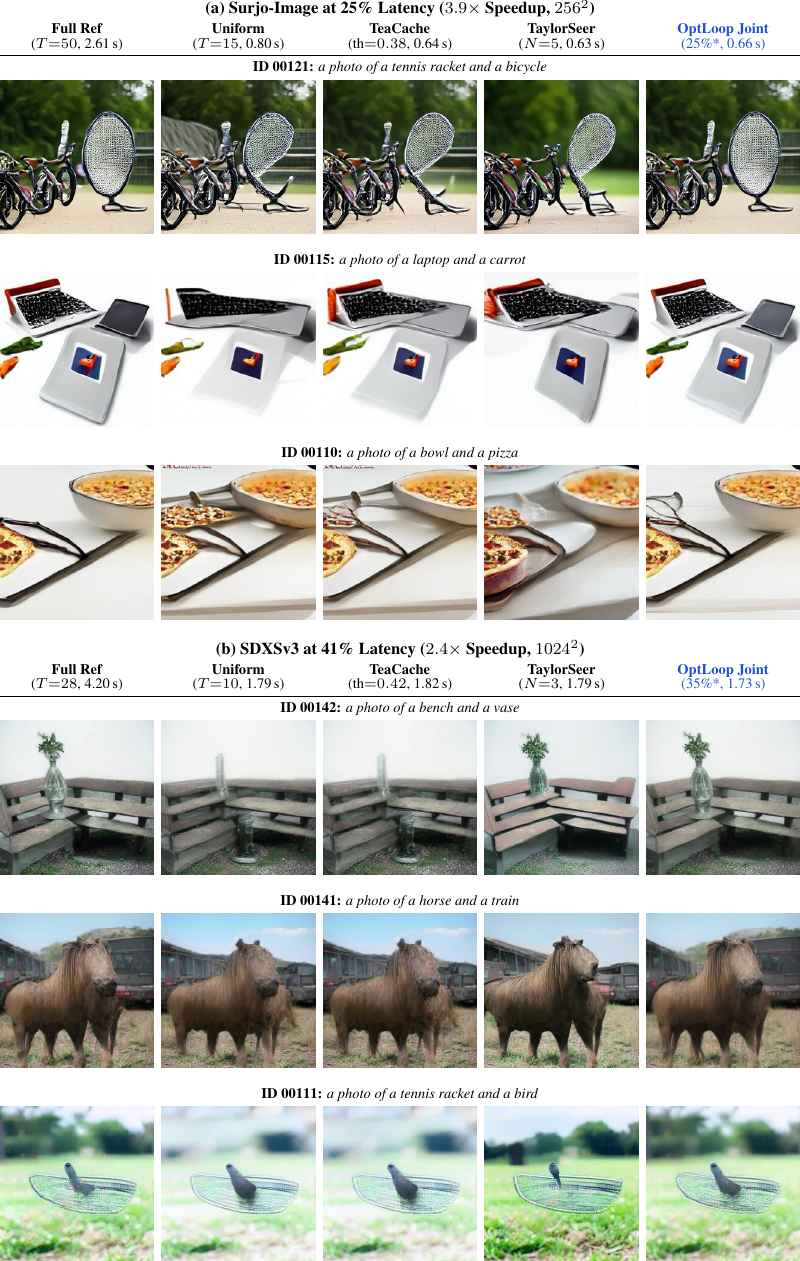}
\caption{\textbf{Matched-seed cross-backbone comparisons on (a) Surjo-Image and (b) SDXSv3.} Held-out GenEval prompts comparing full-depth references against uniform reduction, TeaCache, TaylorSeer, and \method{} (* denotes hybrid $\{0,1,2\}$).}
\label{fig:optloop-appendix-cross-backbone}
\end{figure*}

Finally, \cref{fig:optloop-appendix-geneval-a,fig:optloop-appendix-geneval-b,fig:optloop-appendix-dpg} compare \method{} against \texttt{Full Ref} ($T{=}100, N{=}4$), uniform reduction, analytic grids, TeaCache, TaylorSeer, and \texttt{Step-Only DP} on matched seeds across GenEval and DPG-Bench, and \cref{fig:optloop-appendix-cross-backbone} shows matched-seed visual comparisons on Surjo-Image and SDXSv3.

\FloatBarrier

\end{document}